\documentclass[11pt]{article}

\usepackage[margin=1in]{geometry}
\usepackage{graphicx}
\usepackage{amsmath,amssymb,amsthm}
\usepackage{booktabs}
\usepackage{subcaption}
\usepackage[section]{placeins} %
\usepackage[numbers]{natbib}
\usepackage[hidelinks]{hyperref}
\usepackage{xcolor}

\newtheorem{proposition}{Proposition}

\newtheorem{theorem}{Theorem}
\newtheorem{lemma}{Lemma}
\theoremstyle{definition}
\newtheorem{definition}{Definition}

\newtheorem{example}{Example}
\theoremstyle{remark}

\graphicspath{{figures/}}

\title{Fulfillment Networks as Random Graphs:\\
Two Degree Distributions Predict Aggregate Behavior}
\author{
Daniel Russo\textsuperscript{1,2,}\thanks{Corresponding author: \href{mailto:djr2174@columbia.edu}{djr2174@columbia.edu}.}
\qquad
Harrison Waldon\textsuperscript{2}\\
{\normalsize \textsuperscript{1}Columbia University \qquad \textsuperscript{2}Amazon}
}
\date{\today}

\begin{document}
\maketitle

\begin{abstract}
How little can one know about a fulfillment network's inventory state and still
confidently assess whether it is well positioned for the next order? An exact
assessment involves the full description of which products are stocked where, a high-dimensional object that is difficult to reason about at the scale of modern fulfillment networks. 
We model a snapshot of the stocking pattern as a random bipartite graph whose edges record which products are in stock at which facilities. 
We then propose the \emph{inventory configuration model}, a generative model calibrated to match the observed degree distributions of the graph but whose edges are otherwise drawn independently.
The degrees are familiar operational quantities: a product's degree captures the fraction of facilities stocking it, which we call its \textit{product breadth}; a facility's degree captures the fraction of demand covered by its in-stock assortment, its \textit{facility breadth}.  
Using granular data from one of the world's largest fulfillment networks, we compare the configuration model's predicted probabilities with observed frequencies for several hundred events: that a product is available nearby, that a single facility can fulfill an entire order, and that multiple facilities can do so. 
The events cover different order sizes, distances, basket compositions, and sets of available facilities. 
The model's mean absolute error is under one percentage point.
Omitting either breadth distribution reduces prediction accuracy. In a stylized
spatial setting, we characterize an asymmetry between product and facility
breadth. For single-product orders, expected travel distance is proportional to
the demand-weighted mean of inverse product breadth, so dispersion at a fixed
mean lengthens travel. For multi-product orders, the optimal facility breadth
profile is instead maximally dispersed subject to the product breadths: a nested
stocking pattern minimizes the expected distance to a facility capable of
fulfilling the entire order.
\end{abstract}

\section{Introduction}
\label{sec:intro}

Modern fulfillment networks move an enormous catalog of products through a
complicated spatial web of facilities so that customer orders are met reliably,
quickly, and cheaply. Behind that service lie countless decisions: which products to stock
and in what quantities, where to place them, when to move them between facilities, and which
facility ships each order.

Whether the network is well positioned to fulfill arriving demand depends on
where inventory is held at that moment. Because customer orders are unpredictable and often contain multiple items, the aim is that some nearby facility holds every product in the requested basket. Collocation of those products at a single facility enables shipment \emph{consolidation}: the entire order can ship together from a single facility. Whether this is likely depends on the
\textbf{inventory state}: a record of the quantity of every product held at every
facility at a moment in time.  The decisions listed above are all attempts to reach a well-positioned inventory state and keep the network there.

But the full inventory state is unwieldy to describe, much less optimize. Even
judging whether the network is well positioned seems to require reasoning about
all of it jointly. We ask:
\begin{quote}
\textbf{\emph{Can the inventory state be compressed into a few
simple summary measures while preserving what matters about whether the
network is well positioned?}}
\end{quote}
This paper proposes a way to summarize the inventory state and shows, with data from a massive industrial-scale network, that radical compression can preserve the main measures of whether a network is well positioned. Compressing the state isolates the structural features that drive fulfillment performance. Doing so does not settle the question of how to make operational decisions around inventory procurement, transportation, and storage, but clarifies what those decisions should aim for and makes network positioning easier to evaluate and monitor. 

A brick-and-mortar retail chain can sometimes summarize its inventory state
succinctly. It asks: when a customer walks into a store looking for a product, how
often is it on the shelf? Averaged over stores and over the products customers
seek, this is a single rate, often called a ``service level.'' Service levels are
tracked throughout operations. The service level is an adequate summary when each
customer visits one store seeking one product. Two couplings in a fulfillment
network undo this simplicity.

\begin{itemize}
\item \emph{Coupling across facilities.} A customer is not tied to one store.
  Flexible fulfillment lets any of several facilities serve them, so one
  compensates for another that is out of stock \cite{acimovic2017mitigating}.
\item \emph{Coupling across SKUs.} An order is not a single product. If a single
  facility holds every item in an order, the order can be ``consolidated'':
  shipped from one facility in a single box, which depends on every item at once
  \cite{xu2009benefits,acimovic2015making,jasin2015lpbased}.
\end{itemize}
Both couplings are central topics across operations, the first in the study of flexibility in emergency-vehicle dispatch and spare-parts networks, the second in assemble-to-order systems \cite{song1998order,song2003supply,atan2017assemble}. The challenge is that both seem to
demand joint reasoning across facilities and products that a compression would
discard. How, then, can the inventory state be compressed?

\paragraph{Fulfillment networks as a random graph.} Our answer is to treat the stocking pattern as a random graph and to borrow the configuration model of network science \cite{bender1978asymptotic,molloy1995critical,newman2001random}. We call this the {\bf \emph{inventory configuration model.}} In many organically grown networks, random-graph models calibrated only to a few degree statistics reproduce aggregate behavior despite apparently complex local structure. Adapting this idea to fulfillment networks raises four questions, which we take in turn.

\begin{figure}[!ht]
  \centering
  \includegraphics[width=\textwidth]{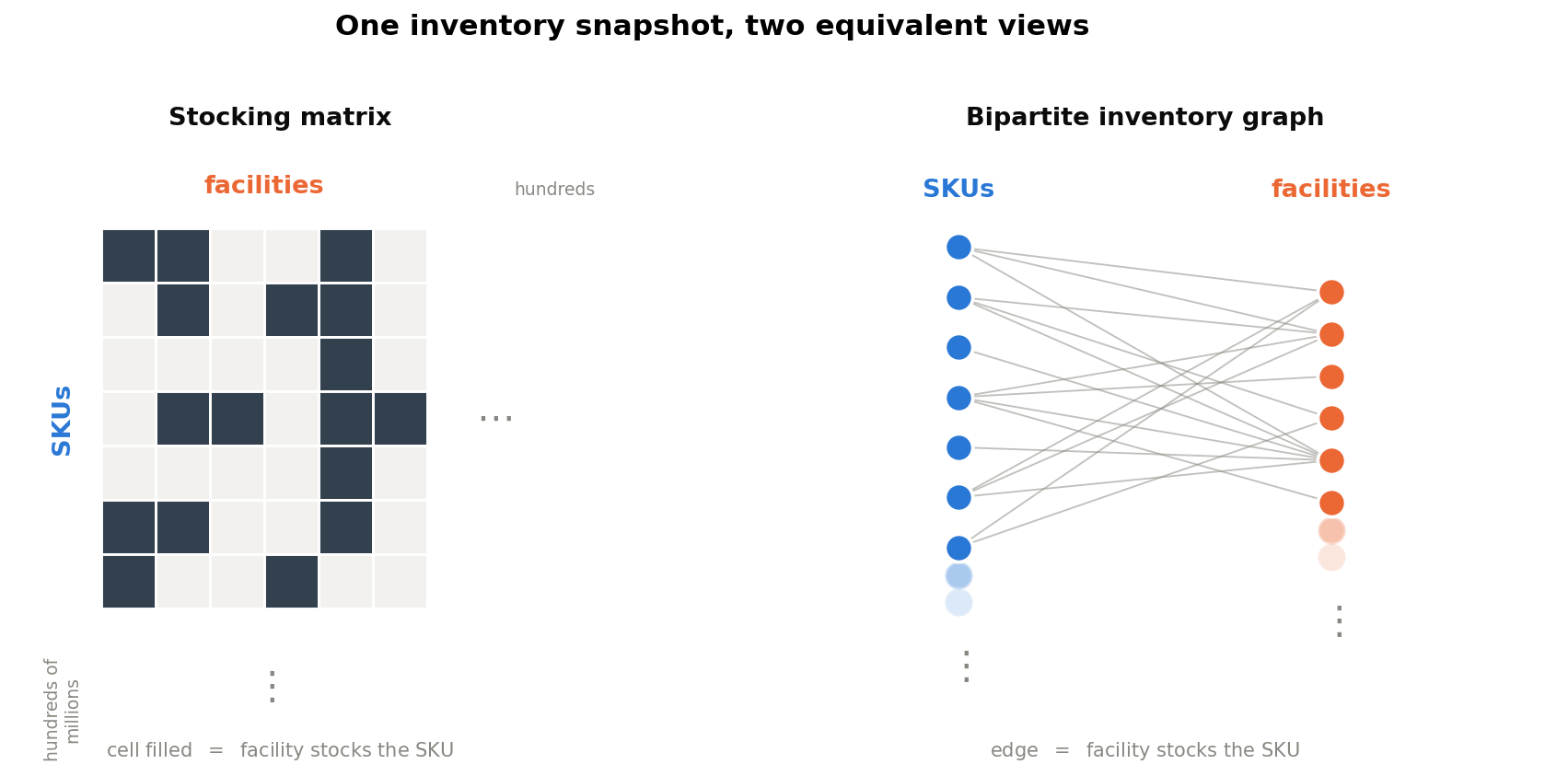}
  \caption{\textbf{Two equivalent representations of the inventory snapshot.} A random-moment
  snapshot of the network is a binary stocking matrix -- SKUs as rows,
  facilities as columns, a filled cell where a facility currently stocks a SKU
  (\emph{left}) -- equivalently a bipartite graph joining each SKU to the
  facilities that stock it (\emph{right}). A filled cell is an edge; the two
  panels are the same object. The true matrix is far larger than depicted, indicated by the faded rows, columns, and
  nodes.}
  \label{fig:matrix-graph}
\end{figure}

\paragraph{Which graph to model \emph{(Q1)}.} We model a network snapshot, taken at a random
moment, as a random bipartite graph whose edges indicate which facilities
currently hold available inventory of which SKUs -- equivalently, a large binary
matrix with SKUs as rows and facilities as columns
(Figure~\ref{fig:matrix-graph}). We focus on this graph for two reasons. First, whether an order can be fulfilled from a given set of facilities depends only on which of them have its SKUs in
stock. Second, Section~\ref{sec:vignette} presents a vignette in which optimized
operations lead to in-stock probabilities of a simple factored form, in which SKU
and facility effects add on the log-odds scale with no interaction, even though
demand and the stocking \emph{quantities} follow arbitrarily complex patterns.

\begin{figure}[!ht]
  \centering
  \includegraphics[width=\textwidth]{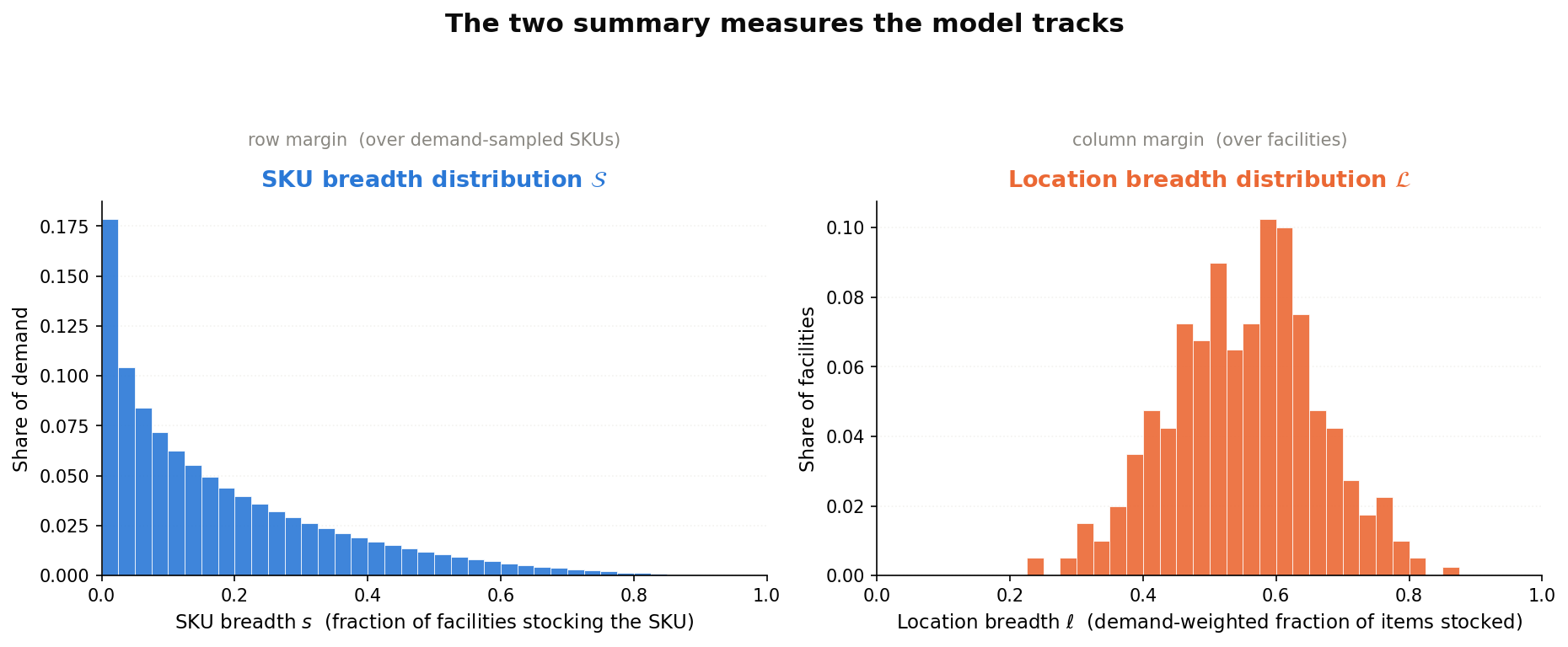}
  \caption{\textbf{Depiction of the two measures the model tracks, on synthetic
  data.} These are the row and column means of the stocking matrix. \emph{Left:} the SKU breadth
  distribution, over demand-sampled SKUs, of the fraction of facilities that
  stock a given SKU. \emph{Right:} the facility breadth distribution, over uniformly weighted facilities,
  of the demand-weighted fraction of demanded SKUs each stocks (its facility breadth). These are the only
  statistics retained; the maximum-entropy completion reconstructs everything else from them.}
  \label{fig:summaries}
\end{figure}

\paragraph{Which summary statistics to track \emph{(Q2)}.} We track statistics of
the degree distributions of the stocking graph. The simplest summary is a single
number, a weighted mean. We weight facilities uniformly and SKUs by their demand share;
the mean is then the probability that a randomly demanded SKU is connected to (in
stock at) a randomly chosen facility. This is somewhat analogous to the network-wide
``service level'' mentioned above. We enrich this summary by tracking heterogeneity
in two directions. \emph{Facility breadth} is the demand-weighted fraction of SKUs a specific facility stocks, and \emph{SKU breadth} is the fraction of facilities stocking a specific SKU. These are the
column and row means of the stocking matrix, respectively, or normalized degrees of the stocking graph. The \emph{facility breadth distribution} weights facilities uniformly, while the \emph{SKU breadth distribution} weights SKUs by demand share. Figure~\ref{fig:summaries} shows both for synthetic data. By the law
of iterated expectations, each breadth distribution has the same mean, equal to the weighted mean above. Beyond that common mean, the two distributions retain information about dispersion in breadth, across facilities in one case and across SKUs in the other.

A full probabilistic model of the stocking graph is a joint distribution over all
of its edges. We take this to be the maximum-entropy distribution consistent with
the observed breadth of every SKU and every facility, which in a sense assumes
nothing beyond those two summaries. This distribution has a simple form: each SKU
appears at each facility independently, with a probability that depends only on
the breadth of the SKU and the breadth of the facility.

\paragraph{Does the configuration model fit an engineered network \emph{(Q3)}?}
The configuration model has been evaluated mainly on networks that form without central design, such as social and biological networks, through many uncoordinated local interactions. In those networks, a random graph matching only a few degree statistics often reproduces aggregate behavior. A fulfillment network does not form this way. Its stocking pattern is engineered by algorithms and teams of scientists
optimizing intricate details. Moreover, countless operational forces might couple which facilities are out of stock or which products are in stock together---for instance, when nearby facilities share upstream supply, or when co-purchased products come from the same supplier. Such forces could easily induce dependencies in the inventory state that no two summary statistics capture. Section~\ref{sec:observable-failures} constructs synthetic examples showing that the quality of the configuration model's predictions degrades severely when geographic or category-level couplings are strong. 

Whether the inventory configuration model fits a real fulfillment network is an empirical question. 
We evaluate the model using data from a large fulfillment network in the United States (Section~\ref{sec:data}). The evaluation covers several dimensions of fulfillment performance: whether a demanded SKU is available nearby, whether an
entire order can ship from one facility, and how many facilities can fulfill it.
We compare model-predicted probabilities with observed frequencies while varying
order size, distance, basket composition, and the set of facilities available.
We also evaluate a counterfactual redistribution of inventory. These comparisons
require the model to capture both couplings above, across facilities and across
SKUs. For the 104 predictions that condition on the network around a customer, the
mean absolute error is under one percentage point and the maximum absolute error
is about three percentage points. The 464 predictions of single-facility fill rates have a
mean absolute error of 0.7 percentage points and a maximum absolute error of
6.3 percentage points (Table~\ref{tab:ablation}). As an ablation, we also evaluate variants
that retain only one breadth distribution, or neither. This further compression
degrades prediction quality: errors of ten points or more become routine.

\paragraph{What does a well-positioned state look like \emph{(Q4)}?} If one accepts
the model, the countless decisions that determine the inventory state affect
whether the network is well positioned only through the two breadth distributions.
One can then ask which shapes of those breadth distributions make for a well-positioned network. Section~\ref{sec:shape} does this for a stylized geographic placement of facilities under which expected fulfillment distances admit exact closed-form expressions. We find a sharp asymmetry between the two breadth distributions: uneven breadth (dispersion) across SKUs hurts, because narrowly stocked SKUs are often available only far from the customer. Uneven breadth (dispersion) across facilities, by contrast, \emph{helps} for multi-SKU orders, and a nested arrangement of inventory that makes facility breadth most uneven is optimal for order consolidation.

\section{The generative model}
\label{sec:model}

\subsection{The stocking graph}
\label{sec:graph}

Consider a fulfillment network serving a contiguous geographic region. It
fulfills demand for $m$ products, or stock-keeping units (SKUs), indexed
$i=1,\dots,m$, with regional demand rates $\boldsymbol\lambda=(\lambda_1,\dots,
\lambda_m)$ normalized to a probability vector ($\sum_i\lambda_i=1$); we call
$\lambda_i$ the \emph{demand share} of SKU $i$. Inventory is stored and
fulfilled from $n$ fulfillment facilities, indexed $j=1,\dots,n$.

Inventory evolves in effectively continuous time: when a customer orders a set of
SKUs, units are immediately earmarked at chosen facilities and drained from the
(virtual) inventory available to later orders, while replenishment arrives at
other random moments. We take both processes as exogenous and ask how well the
network is positioned to fulfill demand as it arrives. To make this precise we
monitor which facilities stock which SKUs at a random snapshot in time -- a random
binary \emph{stocking matrix} $X\in\{0,1\}^{m\times n}$, with $X_{i,j}=1$ when
facility $j$ stocks SKU $i$. Equivalently, $X$ is a bipartite \emph{stocking
graph} joining each SKU to the facilities that stock it
(Figure~\ref{fig:matrix-graph}).

\subsection{Evaluating the network from the stocking graph}
\label{sec:evaluate}

Paired with data on customer orders, the stocking graph lets us evaluate
whether the network was positioned to fulfill orders rapidly, cheaply, and
with operational flexibility. Suppose a customer orders a set of SKUs
$O\subseteq\{1,\dots,m\}$, and let $E\subseteq\{1,\dots,n\}$ be the facilities
eligible to serve the order -- for instance, those within a given distance of
the customer, or those not currently overburdened with other work. The
relevant part of the graph is the subgraph on $O$ and $E$, with adjacency
matrix $X_{O,E}=(X_{ij})_{i\in O,\,j\in E}$. It answers the operational
questions directly. If some column of $X_{O,E}$ is all ones, a single
eligible facility stocks the whole order and it can ship in one box. The
number of such columns measures operational flexibility: how many facilities
the operator could choose among. If some row of $X_{O,E}$ is all zeros, an
SKU is unavailable within the eligible set. Speed and cost enter through the
eligible set. For a distance threshold $r$, let $E(r)$ contain the facilities
within distance $r$ of the customer. An all-ones column in $X_{O,E(r)}$ means
that the order can ship whole from a facility within that radius. The smallest
such $r$ is the distance to the nearest facility capable of fulfilling the
entire order. Each of these measures is a function $f(X_{O,E})$ of
the subgraph alone; they differ in the order, the eligible set, and the
property evaluated.

Each of these measures is defined for a single order and a single snapshot of the
inventory state. The quantities of interest are their averages over the orders
customers place and the associated inventory snapshots:
\begin{equation}
\label{eq:performance}
F(P)\;=\;\mathbb{E}\big[f(X_{O,E})\big],
\qquad X\sim P,\ (O,E)\sim Q,
\end{equation}
where $Q$ is the joint distribution of orders and their eligible sets and
$P$ is the distribution of the stocking graph. Our goal is to replace $P$
with a far simpler distribution $\hat P$ that still reproduces these expectations:
$F(\hat P)\approx F(P)$ for the measures above, across a wide range of order
types and eligibility rules.

The stocking graph changes across time. For instance, it is possible that
entirely new SKUs are launched. Rather than model $X$ as a static
distribution, we model the distribution of $X$ at any moment conditional on
a few features of $X$ at that moment. The next subsection specifies those
features and the conditional distribution.

\subsection{A parsimonious distribution: the  inventory configuration model}

The two features of the stocking graph that we track are, essentially, its two
degree distributions. In the bipartite graph, a SKU's degree is the number of
facilities that stock it and a facility's degree is the number of SKUs it stocks.
We work with normalized, demand-weighted versions of these, defined through a
single sampling experiment. Draw a SKU by demand,
$I\sim\boldsymbol\lambda$, and independently a facility uniformly at random,
$J\sim\mathrm{Unif}\{1,\dots,n\}$. Expectations are over these random indices and
over $X\sim P$. The coarsest summary of the network is the single number
$\mathbb{E}[X_{I,J}]$, the probability that a randomly demanded SKU is in stock at
a random facility. We retain two finer summaries. For each SKU $i$ and each
facility $j$, let
\begin{equation}
\label{eq:margins}
s_i \;:=\; \mathbb{E}\big[X_{I,J}\,\big|\,I=i\big]
\;=\; \frac{1}{n}\sum_{j=1}^{n}\mathbb{E}[X_{i,j}],
\qquad
\ell_j \;:=\; \mathbb{E}\big[X_{I,J}\,\big|\,J=j\big]
\;=\; \sum_{i=1}^{m}\lambda_i\,\mathbb{E}[X_{i,j}].
\end{equation}
These are fixed numbers, the row and column means of the mean matrix
$\mathbb{E}[X]$ under the weights the sampling induces: $s_i$ is the expected
degree of SKU $i$ divided by the number of facilities, and $\ell_j$ is the expected
degree of facility $j$ with each SKU counted by its demand share rather than once.
We call $s_i$ the
\emph{SKU breadth} of $i$, the fraction of facilities that stock it, and $\ell_j$
the \emph{facility breadth} of $j$, the demand-weighted fraction of SKUs it
stocks, which operators call its \emph{in-stock rate}. Substituting the random
index turns each into a random variable,
\begin{equation}
\label{eq:breadth-rv}
S \;=\; s_I \;=\; \mathbb{E}\big[X_{I,J}\,\big|\,I\big]
\qquad\text{and}\qquad
L \;=\; \ell_J \;=\; \mathbb{E}\big[X_{I,J}\,\big|\,J\big],
\end{equation}
the breadth of a randomly demanded SKU and of a randomly chosen facility,
respectively. We write $\mathcal{S}$ and $\mathcal{L}$ for their distributions, the
\emph{SKU breadth distribution} and the \emph{facility breadth distribution}, and
picture both in Figure~\ref{fig:summaries}. By the tower property the two share a
mean, $\mathbb{E}[S]=\mathbb{E}[L]=\mathbb{E}[X_{I,J}]$, but their spreads differ:
$\mathcal{S}$ records how breadth varies across SKUs, $\mathcal{L}$ how it varies
across facilities.

The model has two ingredients. First, for any SKU--facility pair, the stocking probability under $\hat{P}$ depends on the pair only through its two breadths:
\begin{equation}
\label{eq:model}
\hat{P}\big(X_{I,J}=1\,\big|\,I,J\big)\;=\;\sigma\big(\alpha(S)+\gamma(L)\big),
\end{equation}
where $\sigma(z)=\tfrac{1}{1+e^{-z}}$ is the logistic function and $\alpha,\gamma$
are fixed \emph{calibration functions}. Which SKU and which facility are involved
is irrelevant; all that matters is how broadly each is stocked. The calibration
functions are the unique choice, up to a common shift, under which $\hat{P}$
reproduces every SKU breadth and every facility breadth: for $\hat{X}\sim\hat{P}$,
\begin{equation}
\label{eq:calib}
\mathbb{E}\big[\hat{X}_{I,J}\,\big|\,I\big]\;=\;S
\qquad\text{and}\qquad
\mathbb{E}\big[\hat{X}_{I,J}\,\big|\,J\big]\;=\;L .
\end{equation}
In practice we solve these moment conditions on observed data;
Appendix~\ref{app:calibration} gives the algorithm. This is the bipartite
\emph{configuration model} of network science, with $\alpha(s_i)$ and
$\gamma(\ell_j)$ the SKU and facility \emph{fitnesses}
\cite{park2004statistical,squartini2011analytical,saracco2015randomizing}, and the
$\beta$-model of statistics
\cite{holland1981exponential,chatterjee2011random,rinaldo2013maximum}.

The second ingredient is independence: in-stock realizations are independent given the breadths. For an order
$O$ and eligible set $E$, the subgraph under $\hat{P}$ is a matrix of independent
Bernoulli cells,
\begin{equation}
\label{eq:subgraph-law}
\hat{P}\big(X_{O,E}=x\,\big|\,O,E\big)
\;=\;\prod_{i\in O}\prod_{j\in E} p_{ij}^{\,x_{ij}}\,(1-p_{ij})^{1-x_{ij}},
\qquad p_{ij}=\sigma\big(\alpha(s_i)+\gamma(\ell_j)\big).
\end{equation}
Every prediction in this paper is an expectation of some $f(X_{O,E})$ under this distribution. It therefore depends on an order only through the breadths of its SKUs, and
on the eligible set only through the breadths of its facilities.

Three features of this model are worth highlighting.
\begin{enumerate}
\item \textbf{Maximum entropy given the SKU and facility breadth distributions.} The model is calibrated to
  the complexities of the real network only through the SKU and facility breadth distributions, and assumes nothing else. In fact, Appendix~\ref{app:maxent} formalizes that
  among all distributions over stocking matrices matching the SKU and facility breadths,
  $\hat{P}$ is the one of \emph{maximum entropy} -- the conventional default,
  across domains, for assuming as little as possible beyond what is imposed.
\item \textbf{No SKU--facility interaction.} The in-stock probabilities are
  \emph{factored}: SKU and facility effects add on the log-odds scale rather than
  interact, so raising a facility's score $\gamma(\ell_j)$ lifts its stocking odds
  by the same factor for \emph{every} SKU. No SKU is unusually likely to appear at any
  particular facility beyond what its own breadth and that facility's breadth imply.
\item \textbf{No residual dependence.} The cells of $X$ are drawn
  \emph{independently}, so stockouts carry no dependence beyond what the SKU and facility breadth distributions already dictate.
\end{enumerate}
None of these features is obvious for an engineered network. Section~\ref{sec:vignette} shows that an optimizing operator can produce the factored form, and Section~\ref{sec:data} tests all three features against data.

\section{A vignette: optimal stocking makes in-stock probabilities factor even when demand does not}
\label{sec:vignette}

This section works through a stylized model in which every SKU at every facility is
managed independently, each to minimize its own inventory cost. We find that the operator's
optimal stocking levels absorb the full complexity of demand, while the probability
that a SKU is in stock at a facility simplifies into the factored form of
\eqref{eq:model}. The example speaks to two questions from the introduction: why
the graph should record whether a SKU is in stock rather than how much is stocked
(Q1), and why optimization might plausibly produce the factored form (Q3).

\paragraph{The setup.} Fix a SKU $i$ and facility $j$. Imagine we operate them as a textbook continuous-review base-stock system with constant replenishment lead-time and backordering \citep{galliher1959dynamics,axsater2000inventory}. In this setting, the operator monitors inventory continuously and places replenishment orders that arrive after a fixed lead time $\tau_{ij}$. Assume demand follows a stationary process\footnote{Results along these lines sometimes extend to nonstationary demand, an insight pioneered by \citet{veinott1965optimal}, who established the optimality of a myopic base-stock policy in dynamic, nonstationary settings.} and unmet demand is backlogged rather than lost, meaning that when a unit is out of stock, the order is filled after a delay once replenishment arrives. Under the holding and backorder costs introduced below, the optimal policy is stationary and defined by a stationary target inventory position $y_{ij}$: whenever demand occurs, the operator immediately places a replenishment order to restore the inventory position (on-hand plus on-order minus back-orders) to $y_{ij}$. 

At any moment, orders placed more than $\tau_{ij}$ time units ago have arrived, while those placed within the prior $\tau_{ij}$ time units are still in transit. Writing $W_{ij}$ for the demand accumulated over the prior $\tau_{ij}$ time units, net inventory is $y_{ij}-W_{ij}$, and   $X_{ij}=1(y_{ij} > W_{ij})$ indicates whether the location is in stock. Its mean,
\begin{equation}
\label{eq:vignette-ready}
\mathbb{E}[X_{ij}] \;=\; \Pr\!\big(W_{ij} \le y_{ij}\big) \;=\; F_{ij}(y_{ij}),
\end{equation}
 is the long-run fraction of time the cell is in stock; it is also called the \emph{ready rate} \citep[\S3.4.3]{axsater2000inventory}. We place \emph{no} structure on how its cumulative distribution function $F_{ij}$ varies across $i$ and $j$. Take $W_{ij}$ to be continuous with $F_{ij}$ strictly increasing, so that the critical fractile below is met with equality.

\paragraph{Demand does not factor, but optimal stocking makes the ready rates factor.}
Let the operator choose each $y_{ij}$ to minimize the standard holding and backorder
cost, with holding cost $h_j$ per unit of on-hand inventory per unit time -- a
facility attribute (cost of capital and space at $j$) -- and backorder penalty $p_i$
per unit backordered per unit time -- a SKU attribute (the urgency or priority of
$i$). The cost-minimizing level solves a critical fractile,
\begin{equation}
\label{eq:vignette-fractile}
F_{ij}(y^*_{ij}) \;=\; \frac{p_i}{p_i+h_j},
\end{equation}
the familiar newsvendor ratio. These conclusions are standard, and closely follow
Sections~3.2.3, 3.4.3, and 3.4.8 of \citet{axsater2000inventory}.\footnote{ With integer (Poisson) demand the order-up-to level is an integer, so the operator lands on the smallest level at or above the target and $\mathbb{E}[X_{ij}]\ge p_i/(p_i+h_j)$, with a rounding slack that varies by cell and depends on $F_{ij}$, so the in-stock probability again depends (slightly) on demand.} Substituting \eqref{eq:vignette-fractile} into \eqref{eq:vignette-ready},
\begin{equation}
\label{eq:vignette-result}
\mathbb{E}[X_{ij}] \;=\; \frac{p_i}{p_i+h_j}
\qquad\Longleftrightarrow\qquad
\operatorname{logit}\mathbb{E}[X_{ij}] \;=\; \underbrace{\log p_i}_{\alpha_i}
\;+\; \underbrace{(-\log h_j)}_{\gamma_j}.
\end{equation}
The literature presents this result as a critical ratio. Rearranged, it is the
additive log-odds form \eqref{eq:model}: the
SKU score $\alpha_i=\log p_i$ plays the role of $\alpha(s_i)$ and the facility score
$\gamma_j=-\log h_j$ plays the role of $\gamma(\ell_j)$. %

\paragraph{Why there is no SKU--facility  interaction term.} It is easy to misread the factored probabilities in \eqref{eq:model} as ignoring regional demand patterns ---  where beach towels sell disproportionately in Florida and snow shovels in Minnesota --- or to misread the randomness in $X$ as saying that operational  decisions are themselves random. Under a naive, constant stocking level $y$, $\mathbb{E}[X_{ij}]=F_{ij}(y)$
would indeed retain the full SKU-facility interaction in demand. Under optimal stocking, however, the target quantity $y^*_{ij}$ adapts to the local demand distribution $F_{i,j}$ --- putting far more beach towels in Florida than in Minnesota, so that the stock-out probability equals $h_j/(p_i+h_j)$ in both places. The key point is that the stocking matrix $X$ does not represent the decision made by the operator --- which is $y^*_{ij}$ in this example.  Instead, $X$ is the outcome of that decision after it interacts with unpredictable demand.

\section{Empirical validation}
\label{sec:data}

\begin{figure}[!ht]
  \centering
  \includegraphics[width=0.98\textwidth]{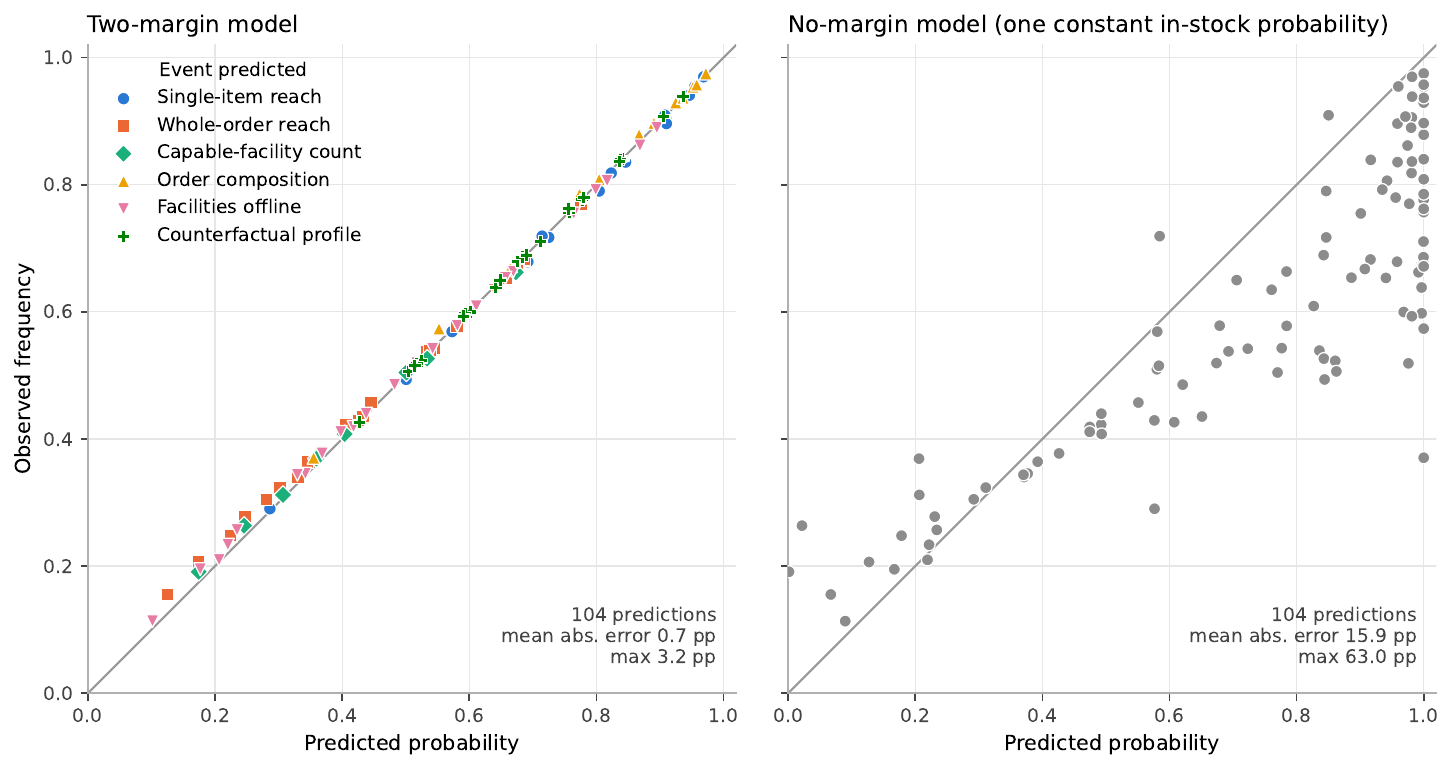}
  \caption{\textbf{The full model predicts diverse fulfillment outcomes; a model calibrated only to the mean breadth does not.} Each point plots the model-predicted probability of an event against its observed frequency in the data; points falling along the diagonal represent accurate predictions. 
  \emph{Left:} the full model's 104 predictions conditioned on the network
  around a customer; together they span probabilities
  from near zero to nearly one, and every prediction is computed from the model calibrated to the two breadth distributions, with no further information about the SKUs or facilities involved beyond their breadths. \emph{Right:} the same events
  predicted with neither breadth distribution, resulting in predicting a common in-stock probability for every SKU and facility. These predictions have errors of ten percentage points or more on most events.}
  \label{fig:headline}
\end{figure}

We evaluate how well the model predicts aggregate fulfillment performance using
data from a large national fulfillment network in the United States. The comparisons span
order size, customer--facility distance, basket composition, facility availability,
and counterfactual inventory profiles. Each comparison concerns an event whose
frequency can be observed in the data, for instance that some facility within a
given distance of the customer has the ordered SKU in stock. This is $F(P)$ in
\eqref{eq:performance} of Section~\ref{sec:evaluate}. We compare the observed
frequency with the probability $F(\hat{P})$ of the same event under the model of
Section~\ref{sec:model}, given by \eqref{eq:subgraph-law} with its scores
$\alpha(\cdot)$ and $\gamma(\cdot)$ calibrated to the two breadth distributions.
The comparisons that condition on the network around a customer yield 104
predictions, plotted in Figure~\ref{fig:headline}, for events ranging in
probability from near zero to nearly one. Their mean absolute error is under one
percentage point and their maximum absolute error is about three points.
Single-facility fill rates contribute 464 additional predictions, summarized in
Table~\ref{tab:ablation}, with a mean absolute error of 0.7 percentage points
and a maximum absolute error of 6.3 points. A model calibrated only to the mean
breadth, $\mathbb{E}[S]=\mathbb{E}[L]$, assigns one
network-wide in-stock probability to every SKU and facility and routinely errs by
ten points or more. Table~\ref{tab:ablation} shows that both breadth distributions
contribute to the accuracy, and that the SKU breadth distribution contributes
far more.

\begin{figure}[!ht]
  \centering
  \includegraphics[width=0.8\textwidth]{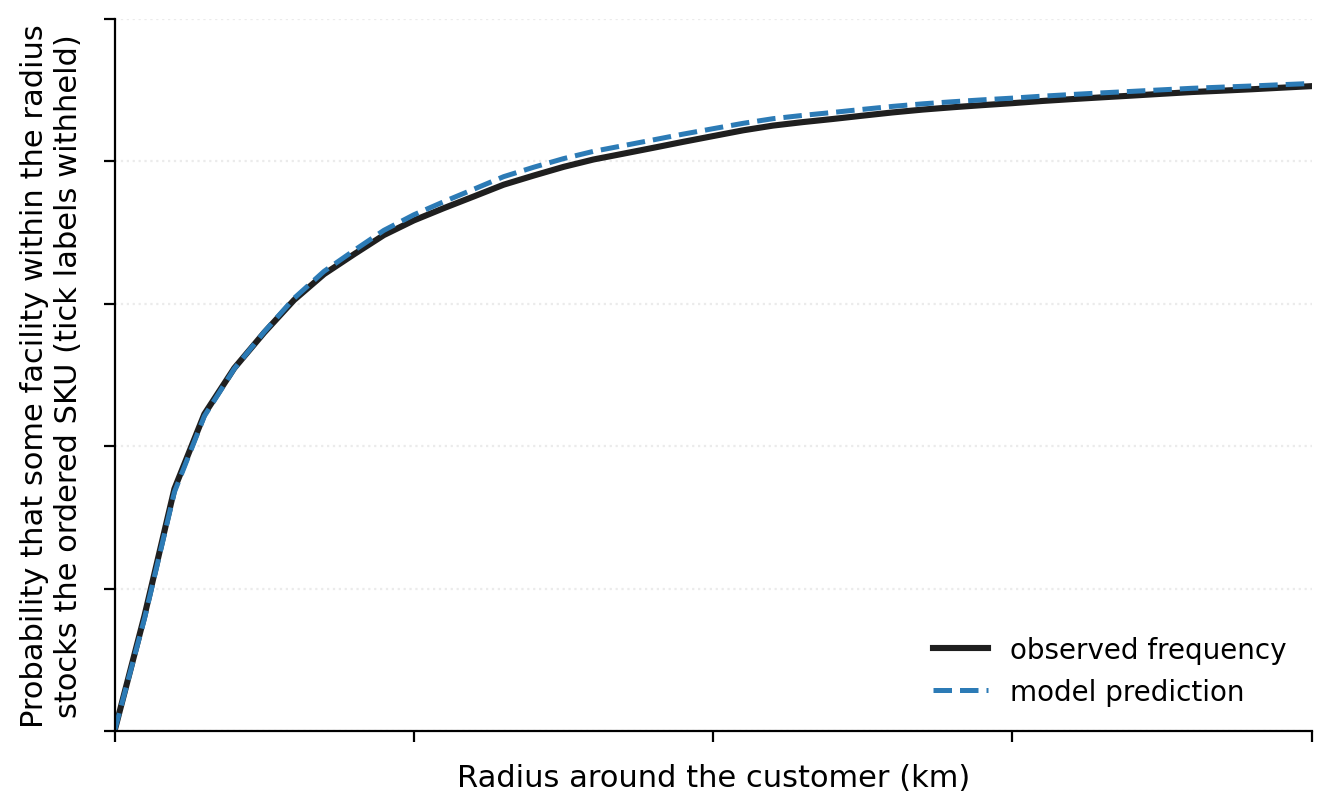}
  \caption{\textbf{Single-item reach: observed against predicted.} The probability  that some facility within a given radius of the customer stocks a randomly ordered SKU, plotted against the radius. The solid line is the observed frequency; the dashed line is the inventory configuration model's prediction, computed from the two breadth distributions and the facilities' distances to the customer. Tick labels on both axes are withheld.}
  \label{fig:coverage-radius}
\end{figure}

\paragraph{Data and protocol.} We evaluate the model using inventory and order data over a twelve-month period from a large e-commerce fulfillment network in the United States. Customers place orders online for delivery, and the retailer fulfills them from a geographically dispersed network of facilities. To construct our sample, we filter to a very broad catalog of small-and-light general merchandise --- excluding bulky or oversized goods--- and focus on the primary network of fulfillment locations that handle the majority of demand for these products. 

We pair each customer order in a very large random sample with the inventory snapshot on the day it was placed. Following
Section~\ref{sec:evaluate}, the observed side of every comparison is the average of an indicator over these orders and snapshots, written $F(P)$. The model prediction is the same functional $F$ applied to $\hat{P}$, the model in \eqref{eq:subgraph-law} calibrated to the SKU and facility breadth distributions and nothing else. Note that SKU breadths are recomputed with each inventory snapshot, remaining faithful to nonstationary dynamics. Counts, distances, and absolute levels are reported in relative or normalized form throughout. 

\paragraph{Operational questions.} Consider the \emph{single-item reach}
comparison in Figure~\ref{fig:headline} and also in Figure~\ref{fig:coverage-radius}. It asks whether
a single ordered SKU is in stock at \emph{at least one} facility within a given
radius of the customer. We can count how often this is true in the sample, and we
can also compute its probability under the model: given the SKU's breadth and the
eligible facilities' breadths, the model assigns each facility a probability
of stocking the SKU, and the SKU is available nearby unless it is out of stock at
every eligible facility. Figure~\ref{fig:coverage-radius} compares the observed and predicted frequencies across radii, showing close alignment.  To simplify the visualization, Figure~\ref{fig:headline} keeps  only four fixed radii. We do this for demand as a whole and separately for demand for fast-, medium-, and
slow-moving SKUs, which we call velocity classes, yielding sixteen comparisons in all. 
The observed frequencies vary greatly with the radius and the SKU velocity, and the model reproduces this variation while conditioning only on the breadths of the SKU and of
the eligible facilities. The remaining comparisons use the same procedure for different operational events and conditions, as described below.

\begin{itemize}
\item \emph{Can at least one nearby facility fulfill a single demanded SKU? (``Single-item reach'') }
  The comparison described above. Varied over four radii and
  three velocity classes (16 comparisons).
\item \emph{Can at least one nearby facility fulfill an entire basket of $k$ demanded
  SKUs? (``Whole-order reach'') } The same event for a multi-SKU order, except
  that a facility counts as in-stock only if it stocks \emph{every} SKU -- the
  shipment-consolidation question, which couples across SKUs and across facilities
  at once. Varied over four radii, for all orders pooled and for order sizes two
  through five (20 comparisons).
\item \emph{Are multiple nearby facilities capable of fulfilling the basket? (``Capable-facility count'')}
  The share of orders for which at least two
  facilities in the order's own region can ship the whole order, so that a backup
  exists, and the share for which at least five can. Varied over order sizes two
  through five (8 comparisons).
\item \emph{How does this vary with the composition of the basket? (``Order composition'')}
  The same shares for two-SKU orders grouped by the velocity mix of
  the pair, from fast--fast to slow--slow (12 comparisons total). Sales velocity is not an input to the model, so this comparison tests whether breadth alone explains the differences across velocity classes.
\item \emph{Is the answer resilient to taking facilities offline? (``Facilities offline'')}
  A random quarter, half, or three quarters of facilities is marked
  ineligible to fulfill the next order, and both reach events are counted and
  predicted on the remaining facilities. Varied over the removed fraction and the
  radius (24 comparisons).
\item \emph{How often does one specific facility hold an entire basket? (``Single facility fill rate'')}
  The share of orders of a given size that a
  particular facility holds in full. This is the one event conditioned on a facility
  rather than on the network around a customer, so it evaluates whether the predictions
  distinguish facilities. Varied over facilities and order sizes two through
  five (464 comparisons, reported in Table~\ref{tab:ablation} rather than plotted).
\item \emph{How would the answers change under a counterfactual redistribution of
  inventory? (``Counterfactual profile'')} We redistribute each SKU's units in a way that may be operationally costly, but
  raises breadth sharply and appears highly beneficial to fulfillment. We use this profile to evaluate whether the model can predict the effect of a change that has not been implemented.
 The observed frequencies come   from rebuilding the stocking matrix under the redistribution and recounting the reach and count events above; the predictions come from the two shifted
  distributions alone. Varied over the two reach events at four radii under a
  national redistribution, and the two capable-count thresholds at order sizes two
  through five under national and regional redistributions  (24 comparisons).
\end{itemize}

\paragraph{Results.}
\label{sec:ingredient}
The full model, calibrated to the two breadth distributions and nothing else, nearly
replicates the observed frequencies across all comparisons. In Figure~\ref{fig:headline}
the points lie along the diagonal for events that almost never happen and events
that almost always do, for one-SKU and five-SKU orders, and for the network as it
is and with three quarters of its facilities removed. Table~\ref{tab:ablation}
compares each event category using models that keep both distributions, one, or neither.
Dropping the SKU breadth distribution produces errors of ten points or more on
five of the seven rows. Dropping the facility breadth distribution costs a few
points on whole-order events and fails only for single-facility fill rates,
where the predictions must distinguish facilities from each other.

\begin{table}[!ht]
\centering\small
\setlength{\tabcolsep}{4.5pt}
\begin{tabular}{l r rr rr rr rr}
\toprule
 & & \multicolumn{2}{c}{Both} & \multicolumn{2}{c}{SKU breadth only} & \multicolumn{2}{c}{Facility breadth only} & \multicolumn{2}{c}{Neither} \\
\cmidrule(lr){3-4}\cmidrule(lr){5-6}\cmidrule(lr){7-8}\cmidrule(lr){9-10}
Event predicted & $n$ & MAE & max & MAE & max & MAE & max & MAE & max \\
\midrule
Single-item reach & 16 & 0.6 & 1.4 & 0.6 & 1.5 & 11.8 & 35.5 & 11.6 & 35.0 \\
Whole-order reach & 20 & 1.3 & 3.2 & 3.1 & 4.8 & 15.0 & 32.8 & 13.8 & 29.7 \\
Capable-facility count & 8 & 0.9 & 1.8 & 3.0 & 4.4 & 21.2 & 35.2 & 21.2 & 32.9 \\
Order composition & 12 & 0.7 & 2.1 & 1.7 & 4.9 & 18.9 & 63.0 & 18.9 & 63.0 \\
Facilities offline & 24 & 0.7 & 2.2 & 1.3 & 3.1 & 9.9 & 24.8 & 9.5 & 23.3 \\
Single-facility fill rate & 464 & 0.7 & 6.3 & 5.4 & 25.4 & 5.2 & 8.3 & 7.8 & 22.8 \\
Counterfactual profile & 24 & 0.2 & 0.5 & 0.7 & 1.4 & 24.6 & 46.4 & 23.9 & 45.7 \\
\bottomrule
\end{tabular}
\caption{\textbf{Both breadth distributions matter, and SKU breadth matters most.}
Mean absolute error (MAE) and maximum absolute error, in percentage points, between
predicted probabilities and observed frequencies across the $n$ comparisons in
each row. The four column groups keep both breadth distributions, SKU breadth only, facility breadth only, or neither.
With a single network-wide in-stock probability (neither) or one rate per facility
(facility breadth only), errors reach ten points or more in every event category
except single-facility fill rate. With SKU breadth alone, reach predictions remain
fairly accurate, but every facility receives the same predicted fill rate.}
\label{tab:ablation}
\end{table}

\subsection{Observable failures of the configuration model in synthetic experiments}
\label{sec:observable-failures}

We give two synthetic examples in which the stocking graph has structure beyond the two breadth distributions, and show that the prediction errors are then large. In this sense, the strong empirical performance observed above is not a priori obvious. 

Give each SKU a category $a_i \in \{-1,+1\}$ and each facility a type $b_j \in \{-1,+1\}$, and draw the cells of $X$ independently with
\begin{equation}
\Pr(X_{ij}=1) \;=\; \sigma\bigl(\alpha_i + \gamma_j + \theta\, a_i b_j\bigr).
\label{eq:extra-factor}
\end{equation}
At $\theta=0$ this is the configuration model. For $\theta>0$, a facility is more likely to stock SKUs of its own type, with odds $e^{2\theta}$ times as large as for SKUs of the other category. For each $\theta$ we calibrate the configuration model to the SKU and facility breadths implied by \eqref{eq:extra-factor}, as in Section~\ref{sec:model}. We then compare its predictions with the true probabilities of single-item reach and of whole-order reach for two-SKU orders, at four radii.

\begin{itemize}
\item[\textbf{A.}] \emph{Facility type follows geography.} Facilities in one half of the region have type $+1$ and facilities in the other half have type $-1$. The two SKUs in an order are drawn independently. Facilities near a customer usually share a type, so they tend to be in stock or out of stock of a given SKU together.
\item[\textbf{B.}] \emph{Baskets are drawn within one category.} Facility types are assigned at random, independently of location, and the two SKUs in an order have the same category. SKUs that are ordered together then tend to be in stock at the same facilities.
\end{itemize}

\begin{figure}[!ht]
\centering
\includegraphics[width=0.85\textwidth]{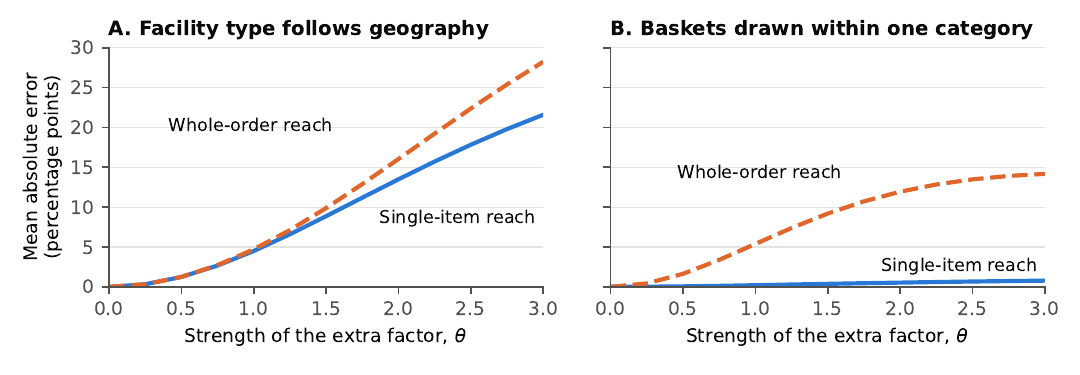}
\caption{\textbf{Prediction error of the configuration model on synthetic networks with one extra factor.} Mean absolute error between predicted and true probabilities, averaged over four radii and five draws of the network. Each network has 600 SKUs with equal demand shares and 100 facilities placed uniformly at random on a circle, with $\alpha_i \sim N(-1, 1.5^2)$ and $\gamma_j \sim N(0, 0.5^2)$. The radii contain 2, 5, 10, and 20 facilities on average.}
\label{fig:observable-failures}
\end{figure}

In both cases the error is zero at $\theta=0$ and increases with $\theta$ (Figure~\ref{fig:observable-failures}). In case A, the error for both events is about 5 percentage points at $\theta=1$ and above 13 percentage points at $\theta=2$. The predicted probabilities are too high, because the configuration model treats the facilities near a customer as independent, overlooking that if one nearby facility lacks a SKU, its neighbors are likely to lack it as well. In case B, the error for whole-order reach is about 5 points at $\theta=1$ and 12 points at $\theta=2$, and the predicted probabilities are too low. The error for single-item reach stays below one point, because the facilities near a customer still stock a given SKU independently of one another.

If a real network has important structure of either type A or B, then the accuracy of the basic inventory configuration model would degrade. In principle however, one can incorporate such structure by adding additional features, like the interaction term in \eqref{eq:extra-factor}.

\section{Describing well-positioned inventory states}
\label{sec:shape}

Under the inventory configuration model, aggregate fulfillment performance is governed by the SKU and facility breadth distributions. As a result, we can describe the inventory states operational decisions should aim for in terms of these two distributions. To build intuition---and to illustrate how the configuration model might be used to derive analytical insights---this section studies a purposefully stylized setting in which facilities are placed at random along a line and there is a simple cost to maintaining high inventory breadth. 

Our focus is on the shape of the two breadth distributions, which captures how unevenly breadth is spread across SKUs and across facilities. Raising the mean breadth obviously improves most fulfillment metrics and that is not our primary focus. We find two contrasting principles:
\begin{itemize}
\item {\bf  Breadth should be spread more evenly across SKUs.} Heterogeneity in breadth across SKUs lengthens the distance to the nearest
  capable facility. In our model, the expected distance to the nearest facility
  stocking a randomly demanded SKU depends not on mean breadth $\mathbb{E}_{S\sim\mathcal{S}}[S]$, but on the mean of \emph{inverse breadth} $\mathbb{E}_{S\sim \mathcal{S}}[1/S]$. So per unit of demand, a SKU stocked at one percent of  facilities contributes one hundred times as much to this expected distance as a SKU stocked at every facility. Optimizing distance against a simple cost of stocking breadth results in a \emph{square root stocking rule}, where the optimal stocking breadth for a SKU scales with the square root of its demand share rather than linearly. This means the optimal stocking breadth of SKUs is far more homogeneous than their demand shares. We find that optimal breadths are even flatter when orders contain multiple SKUs, because a single narrowly stocked item bottlenecks the entire basket.
\item {\bf Breadth should be spread unevenly across facilities.} Heterogeneity in breadth across facilities shortens the distance to the nearest capable facility for multi-SKU orders. Because a single facility must stock \emph{every} SKU in an order to fulfill it completely, a few very broadly stocked facilities outperform many independent facilities of moderate breadth. For any given SKU breadth distribution, the optimal facility breadth distribution is as dispersed as possible (in the sense of majorization). It takes the form of a \emph{nested stocking pattern}, in which each facility stocks every SKU whose breadth exceeds a facility-specific cutoff. 
\end{itemize}

\subsection{The Poisson model of distance to a capable facility}
\label{sec:shape-service}

Our measure of service is the distance $D$ from the customer to the nearest \emph{capable} facility: one that stocks every SKU in the customer's order $O$.  While the configuration model gives clean analytical expressions for the probability that a capable facility exists within a fixed radius $r$ (the neighborhood $E(r)$ from Section~\ref{sec:evaluate}
) it imposes no structure on how $E(r)$ grows with $r$, making minimal distance hard to study analytically. To obtain tractable formulas, we impose three assumptions on how facilities are distributed spatially:
\begin{enumerate}
    \item \emph{Infinite facilities placed along a line.} Rather than work with a finite set of $n$ facilities, we place an infinite set of facilities along the real line, with locations $\Phi=\{z_j\}\subset \mathbb{R}$.
    \item \emph{Spatial homogeneity.} The locations $\Phi$ follow a homogeneous Poisson process of intensity $\mu$. We measure distances in units of the mean distance from any point to the nearest facility, $C:=1/(2\mu)$.
    \item  \emph{Independence from geography.} Each facility $j$ draws a breadth $L_j\sim \mathcal{L}$ independently across facilities and independently of the locations $\Phi$. The draw of the customer order $O$ is independent of both facility locations and facility breadths. 
\end{enumerate}

Since the facility locations process is homogeneous and independent of demand, we may place the customer at the origin $0\in \mathbb{R}$ without loss of generality.

Together, these assumptions mean that the set of facilities within any radius $r$ of a customer is generated by drawing the number of facilities from a Poisson distribution with mean $2 \mu r$ and then assigning each an independently drawn facility breadth.

\subsection{Optimal breadth with single-SKU orders}
\label{sec:shape-sku-new}
\label{sec:shape-sku-formula}

We begin with orders for a single SKU. Here only the SKU breadth distribution $\mathcal{S}$
matters; the facility breadth distribution $\mathcal{L}$  affects the distance to a capable
facility only for multi-SKU orders, the subject of Section~\ref{sec:shape-fc-new}.

Fix a SKU of breadth $s$.  Under the configuration model, the marginal probability that a facility (whose own breadth is a random draw $L\sim \mathcal{L}$) stocks the SKU is $s$; see \eqref{eq:calib}.  By Section~\ref{sec:shape-service}, the number of facilities within radius $r$ of the customer follows a Poisson distribution with mean $r/C$.  The number of facilities that are within radius $r$ \emph{and also} stock the SKU follows a Poisson distribution with mean $sr/C$.  The distance $D$  to the nearest capable facility exceeds $r$ exactly when this count is zero, giving the following result. 

\begin{proposition}[Single-SKU distance]
\label{prop:single-distance}
For a SKU of breadth $s$, let $D$ be the distance from the customer to the
nearest facility that stocks it. Then $D$ is exponential with rate $2\mu s$,
\[
\Pr(D>d\mid s)=e^{-2\mu s\,d},\qquad
\mathbb{E}[D\mid s]=\frac{C}{s},
\]
and averaging over a demand-sampled SKU with breadth $S\sim\mathcal{S}$,
\[
\mathbb{E}[D]\;=\;C\,\mathbb{E}\!\left[\tfrac1S\right] .
\]
\end{proposition}
\noindent The seemingly natural single diagnostic of a network's breadth is the mean $\mathbb{E}[S]$,
the probability that a randomly demanded SKU is stocked at a randomly chosen facility. Distance, however, is governed by the mean of \emph{inverse} breadth. For a SKU stocked at $25\%$ of facilities, about four facilities must be checked on average before one that has it in stock is found; for $5\%$, about twenty. Because $1/s$ is strictly convex, Jensen's inequality implies $\mathbb{E}[1/S] \geq 1/\mathbb{E}[S]$, with equality only when all SKUs have the same stocking breadth. Holding the demand-weighted mean $\mathbb{E}[S]$ fixed, dispersion in breadth across SKUs lengthens distance.

\subsubsection{Trading off distance with breadth costs}

By Proposition~\ref{prop:single-distance}, the expected distance to the nearest
capable facility is $C\sum_i \lambda_i/s_i$, where $\lambda_i$ is the demand share of SKU $i$ (see Section~\ref{sec:graph}). We now choose the breadths $s_1,\dots,s_m$ to trade this distance off
against a cost of breadth.

Consider first a cost proportional to total breadth:
\[
\min_{s_1,\dots,s_m \in [0,1]} \,
\underbrace{ C \sum_{i=1}^{m} \frac{\lambda_i}{s_i}}_{\text{Distance}}
\;+\;
\underbrace{ c \sum_{i=1}^{m} s_i }_{\text{Breadth cost}} .
\]
Total breadth $\sum_i s_i$ equals $\frac{1}{n}\sum_{j=1}^{n}\sum_{i=1}^{m} X_{ij}$,
the average number of distinct SKUs a facility stocks. Therefore, the cost might be thought of as a price for the complexity of managing a system where each facility stores many distinct SKUs.   One might also think of this as a shadow cost of storage space in a setting where each stocked SKU occupies its own storage bin, whatever quantity is held in it. The solution is
\[
s_{i}^* = \begin{cases}
  \sqrt{C\lambda_i/c}, & \lambda_i < c/C, \\
  1, & \lambda_i \ge c/C.
\end{cases}
\]
Below the cap, where $\lambda_i<c/C$, breadth follows a \textbf{square-root stocking law}, $s_i^*\propto\sqrt{\lambda_i}$. Slow sellers are stocked less broadly than fast ones, but stocking breadths are not as uneven as demand rates: a SKU demanded $100$ times as often as another is stocked only $10$ times as broadly. If instead the cost of breadth rises
with demand share, in proportion to $\lambda_i^{\theta}$ for some
$\theta\in[0,1]$, the same calculation gives $s_i^*\propto\lambda_i^{(1-\theta)/2}$
below the cap (Appendix~\ref{app:shape-proofs}). The exponent falls from one half toward zero as the cost of a stocked SKU--facility pair comes to scale with the SKU's demand, at which point all SKUs are stocked with the same breadth.

\subsection{Optimal breadth with multi-SKU orders}
\label{sec:shape-fc-new}
\label{sec:shape-both}

For multi-SKU orders, both the SKU breadth distribution and the facility breadth
distribution affect performance. We first fix an arbitrary SKU breadth distribution
and identify the best facility breadth distribution to choose in response. Then, in
Section~\ref{sec:shape-opt-breadth}, we derive the full optimum by optimizing the
SKU breadth distribution. 

\subsubsection{Distance distribution.} We begin our analysis by extending Proposition~\ref{prop:single-distance} to multi-SKU orders. Under the inventory configuration model, conditioned on its breadth $L$, a facility stocks a SKU of breadth $s$ with probability
$p(s,L)=\sigma(\alpha(s)+\gamma(L))$. Given its breadth $L$, a facility therefore stocks every SKU in an order $O$ whose SKUs have breadths $s_1,\dots,s_k$ with probability $\Big[\prod_{t=1}^{k}p(s_t,L)\Big]$. Averaging over $L\sim {\mathcal{L}}$, each facility is capable of entirely fulfilling $O$ with probability 
\begin{equation}
\label{eq:order-breadth}
s(O) \;=\; \mathbb{E}_{L\sim\mathcal{L}}\Big[\prod_{t=1}^{k}p(s_t,L)\Big],
\end{equation}
which we call the \emph{breadth} of an order. By the same Poisson thinning argument used in Section~\ref{sec:shape-sku-formula}, the number of capable facilities within radius $r$ follows a Poisson distribution with mean $s(O)r/C$. Therefore, 
\begin{equation}
\label{eq:order-distance}
\Pr\big(D>d \mid O\big) \;=\; e^{-2\mu\,s(O)\,d},
\qquad
\mathbb{E}\big[D \mid O\big] \;=\; \frac{C}{s(O)} .
\end{equation}
Everything about the stocking pattern impacts distance through this one number, $s(O)$.

\subsubsection{Facility heterogeneity and the nested design}

Nothing in the model distinguishes one facility from another, and for single-SKU
orders a symmetric design across facilities was optimal. For multi-SKU orders,
designed asymmetry across facilities can have large benefits.

\begin{example}\label{ex:simple_majorizing_stocking}
Suppose every SKU has breadth $0.5$. If facilities are symmetric, each stocks a
demanded SKU with probability one half, independently, so a facility stocks all $k$
SKUs of an order with probability $2^{-k}$ and
$\mathbb{E}[D \mid |O|=k] = C\,2^{k}$. Now let half the facilities stock every SKU
and the other half none. Every SKU still has breadth $0.5$, but every order,
whatever its size, can be filled by half the facilities, and
$\mathbb{E}[D \mid |O|=k] = 2C$.
\end{example}

\noindent A few very broadly stocked facilities stock all SKUs in a large order
more often than many facilities of moderate breadth. This creates an incentive to
introduce asymmetry across facilities even when nothing distinguishes them a
priori. To find the best asymmetry for a general $\mathcal{S}$, we need to
describe the stocking patterns consistent with it.

Rather than optimize only over the configuration model of Section~\ref{sec:model},
we solve a \emph{relaxed} problem. The configuration model allows only stocking
probabilities of the logistic form $\sigma(\alpha(s)+\gamma(\ell))$. The relaxed
problem allows any function $p(s,\ell)$ that gives the probability that a SKU of
breadth $s$ is in stock at a facility of breadth $\ell$, provided it is consistent
with the two breadth distributions in the sense of Definition~\ref{def:admissible}
below. We call such a $p$ a \emph{cell function}, overloading the notation used
above for the logistic form. Equations \eqref{eq:order-breadth} and
\eqref{eq:order-distance} hold for any cell function, because their derivation did
not use the logistic form. The relaxation will turn out to deliver a solution to
the original problem as well.
\begin{definition}[Admissible pair]
\label{def:admissible}
Given a SKU breadth distribution $\mathcal{S}$, a cell function $p$ with values in
$[0,1]$ and a facility breadth distribution $\mathcal{L}$ form an \emph{admissible}
pair if
\begin{equation}
\label{eq:admissible}
\underbrace{\mathbb{E}_{L\sim\mathcal{L}}\big[p(s,L)\big] = s}_{\text{SKU}}
\ \ \text{for } \mathcal{S}\text{-a.e. } s,
\qquad
\underbrace{\mathbb{E}_{S\sim\mathcal{S}}\big[p(S,\ell)\big] = \ell}_{\text{facility}}
\ \ \text{for } \mathcal{L}\text{-a.e. } \ell .
\end{equation}
\end{definition}
\noindent The SKU condition says each SKU is stocked at the right fraction of facilities. The facility condition says each facility stocks the right demand-weighted fraction of SKUs, so that $\mathcal{L}$ is the facility breadth distribution induced by $p$. Averaging either condition against the other shows that every admissible $\mathcal{L}$ has the same mean as $\mathcal{S}$. Therefore, for fixed SKU breadth distribution $\mathcal{S}$, optimizing $\mathcal{L}$ is choosing the distribution's shape, with its mean held fixed. 

The stocking pattern in Example~\ref{ex:simple_majorizing_stocking} was extreme:
each facility stocked either every SKU or none. With a general SKU breadth
distribution that is impossible, since SKUs of different breadths must be stocked
by different numbers of facilities. The appropriate generalization of the pattern in
Example~\ref{ex:simple_majorizing_stocking} turns out to be the ``nested'' design
defined below.
\begin{definition}[Nested design]
A stocking pattern is \emph{nested} if any facility that stocks a SKU of breadth
$s$ also stocks every SKU of breadth $s'\ge s$. The smallest breadth a facility
stocks is its \emph{cutoff}.
\end{definition}
\noindent A facility with cutoff $s$ stocks exactly the SKUs of breadth at least
$s$, so its breadth is the survival function of $\mathcal{S}$ at $s$,
$\bar F_{\mathcal{S}}(s) := \Pr_{S\sim\mathcal{S}}(S\ge s)$, and the cell function
of a nested design is
\begin{equation}\label{eq:nested-p}
p^*(s,\ell)\;=\;\mathbf{1}\big\{\bar F_{\mathcal{S}}(s)\le \ell\big\}.
\end{equation}

\begin{lemma}[The nested design]
\label{lem:nested-margin}
Fix $\mathcal{S}$. Exactly one facility breadth distribution makes
$(p^*,\mathcal{L})$ admissible, namely $\mathcal{L}^*$, the distribution of
$\bar F_{\mathcal{S}}(U)$ for $U$ uniform on $[0,1]$. For every admissible pair
$(p,\mathcal{L})$, $\mathcal{L}^*$ majorizes $\mathcal{L}$: it is a mean-preserving
spread of $\mathcal{L}$, so every convex function has at least as large a mean under
$\mathcal{L}^*$ \citep{hadar1969rules,hanoch1969efficiency}.
\end{lemma}
\noindent The proof is in Appendix~\ref{app:extremal}. The lemma says that nesting produces the most
dispersed facility breadth distribution consistent with $\mathcal{S}$.
Appendix~\ref{app:extremal} also proves a converse: given the breadth distributions $(\mathcal{S},\mathcal{L}^*)$, nesting is the only admissible stocking pattern, so
these two distributions determine the stocking pattern completely.

The next result shows that the nested design minimizes the expected distance to a
capable facility \emph{simultaneously} for all order compositions $O$.
\begin{proposition}\label{prop:nesting}
Under any admissible pair $(p,\mathcal{L})$, and any order $O$ consisting of
breadths $s_{1},\ldots, s_{k}$,
\[
\mathbb{E}\big[D\mid O\big]\;\ge\;\frac{C}{ \min\{s_{1},\ldots, s_{k} \} } .
\]
The nested design attains this bound.
\end{proposition}
\begin{proof}
Order the breadths as $s_1 \leq \cdots \leq s_k$. Any facility that stocks the
full order stocks the first SKU, so the distance to the nearest capable facility is
at least the distance to the nearest facility stocking a SKU of breadth $s_1$,
whose mean is $C/s_1$ by Proposition~\ref{prop:single-distance} under any
admissible pair. Under nesting, any facility that stocks the first SKU also stocks
every other SKU in the order, so the two distances coincide.
\end{proof}

\paragraph{From optimization over cell functions to maximum-entropy models.}
Two remarks connect this to the model of Section~\ref{sec:model}. First,
Definition~\ref{def:admissible} enlarges the space of distributions over which we
optimize. It admits any cell function consistent with the two breadth distributions,
not only the maximum-entropy one, so the optimization in this section runs over a
larger set than the model from Section~\ref{sec:model}. Second, the optimum
nonetheless lies within the model class, in a limiting sense. Because the nested
design is the only pattern consistent with its own breadths, it is also the
maximum-entropy pattern for those breadths. It is not of the logistic form
\eqref{eq:model} for any finite scores $\alpha(\cdot)$ and $\gamma(\cdot)$, but it
is the limit of logistic models in which the scores diverge: with
$\alpha(s)=-t\,\bar F_{\mathcal{S}}(s)$ and $\gamma(\ell)=t\,\ell$, the cell
probability $\sigma\big(t(\ell-\bar F_{\mathcal{S}}(s))\big)$ tends to
\eqref{eq:nested-p} as $t\to\infty$.

\paragraph{Scaling with order size under the nested design.}
For a size-$k$ order, write $D_k$ for the distance to the nearest capable facility
and $S_1,\dots,S_k$ for the breadths of its SKUs. Then
\[
\mathbb{E}[D_k]\;=\;C\,\mathbb{E}\!\left[\frac{1}{\min_{t\le k}S_t}\right].
\]
To gain intuition, consider the case where SKU breadths are independent draws from $\mathcal{S}$.
Then, larger orders are more likely to contain a narrowly stocked SKU, so their nearest capable facility is farther on average. However, we do not see the exponential growth of distance with order size that symmetric facilities produced in Example~\ref{ex:simple_majorizing_stocking}. In fact, expected distance is bounded independently of order size if every SKU's breadth is bounded below: if every SKU has breadth at least $s_{\mathrm{low}}$, then $\mathbb{E}[D_k]\le C/s_{\mathrm{low}}$ for every $k$.

\subsubsection{Optimal breadth given nesting}
\label{sec:shape-opt-breadth}

By Proposition~\ref{prop:nesting}, the optimal facility breadth distribution is the
nested one for any $\mathcal{S}$, so the problem reduces to optimizing breadth
alone. Under the nested design, the nearest capable facility for an order is the
nearest facility stocking its most narrowly stocked SKU. The question is how this
changes the optimal breadth profile relative to the single-SKU case.

We make two new modeling choices. First, we assume that the SKUs in an order are
independent draws from demand, so their breadths are independent draws from
$\mathcal{S}$. That assumption was not made elsewhere in the paper. Second, we measure distance per SKU rather than per order, because a delayed order
of many SKUs delays more items.\footnote{Measuring per order instead drops the factor $|O|$ from $w_i$ below, leaving the probability that $i$ is the narrowest SKU in $O$. Optimal breadth still varies less across SKUs than under the square-root law, but the effect is smaller.}
With an order-size mix $\pi$, the objective is
\begin{equation}
\label{eq:service-objective}
\underbrace{\sum_k \pi_k\,k\,\mathbb{E}[D_k]}_{\text{Distance}}
\;+\;
\underbrace{c\sum_{i=1}^{m} s_i}_{\text{Breadth cost}} .
\end{equation}
By Proposition~\ref{prop:nesting}, the distance term is minimized over
$\mathcal{L}$ by the nested design, under which an order's distance is set by its
narrowest SKU. Summing over which SKU that is,
\begin{equation}
\label{eq:delay-weight}
\min_{\mathcal{L}}\, \sum_k \pi_k\,k\,\mathbb{E}[D_k]
\;=\; C\sum_{i=1}^{m}\frac{w_i}{s_i},
\qquad
w_i \;:=\; \mathbb{E}\Big[\,|O|\cdot\mathbf 1\big\{i \text{ is the narrowest SKU in } O\big\}\,\Big],
\end{equation}
where $w_i$ is the expected number of SKUs delayed by SKU $i$ and ties are broken
arbitrarily. The objective mirrors that of the single-SKU problem in
Section~\ref{sec:shape-sku-new}, with the demand share $\lambda_i$ replaced by the
new weight $w_i$.

\begin{proposition}[Optimal breadth with multi-SKU orders]
\label{prop:compression}
Suppose $w_i$ is nondecreasing in $\lambda_i$. Then the breadth profile minimizing
\eqref{eq:service-objective} is
\[
s_i^* \;=\; \min\left\{1,\;\sqrt{\frac{C\,w_i}{c}}\right\} .
\]
\end{proposition}
\noindent The proof, and the case in which the hypothesis fails, are in
Appendix~\ref{app:shape-proofs}.

With single-SKU orders, the optimal breadth of a SKU is proportional to the square
root of its demand share. With multi-SKU orders, demand share is replaced by $w_i$,
the expected number of SKUs whose delivery is delayed because SKU $i$ is the most
narrowly stocked SKU in their order. Fast sellers are rarely the most narrowly
stocked SKU in an order, so $w_i$ grows more slowly than $\lambda_i$, and optimal
breadth varies less across SKUs than the square-root law prescribes. The larger the typical order, the flatter the SKU breadth profile.

\section{Related literature}
\label{sec:related}

\paragraph{Consolidation and assemble-to-order systems.} 
Shipping a multi-SKU order from a single facility in a single package, often called
consolidation, is a primary cost driver for light packages where the fixed cost
per shipment dominates \cite{xu2009benefits}.  Consolidation couples the SKUs within an order, since an order ships
whole only if one facility stocks every SKU in it (or there is a costly transshipment). In the fulfillment literature, consolidation is typically studied as a real-time routing problem: given current inventory, which facility ships each item of an
arriving order and whether to split it, given the inventory on hand
\cite{xu2009benefits,acimovic2015making,jasin2015lpbased}. The same mathematical
structure appears elsewhere in inventory management, most prominently in
assemble-to-order systems. Dell is the standard example: in the 1990s it let consumers configure a desktop computer and
assembled it after receiving the order, so a facility could build the machine only if every requested component was on hand. A common framework in the academic literature manages each component with its own base-stock policy and asks how
order-level performance depends on the base-stock levels \cite{song1998order,song2002performance,lu2003order,lu2005orderbased,song2003supply,atan2017assemble}.

Our problem differs from the ATO literature in three ways. First, we do not optimize a class of
replenishment policies. Instead, we ask how far the inventory state can be compressed while still predicting immediate fulfillment capability. Second, ATO models typically track inventory at a single facility over time, computing long-run fill rates by averaging across time. We instead take a single-moment snapshot of a multi-facility network, using each SKU's breadth across facilities to predict immediate order fulfillment.  Because we calibrate to a single point in time, our predictions are robust to temporal patterns---such as seasonal cycles or synchronized replenishment---in which SKUs are broadly stocked during some periods and depleted together during others.  Third, while the mathematical structure is similar, an assemble-to-order system typically has a few components common to most configurations, which are drained by nearly all demand and therefore tend to stock out together. An e-commerce fulfillment network has a very large catalog of SKUs and stockouts of distinct SKUs are likely less correlated than in assemble-to-order systems.  These differences may explain why a conditional independence assumption is accurate in our setting, even though component stockouts are correlated in classical assemble-to-order systems \cite{song1998order}.

\paragraph{Fulfillment flexibility and risk pooling.}
A second notable feature of our problem is fulfillment flexibility: a customer's
order can be served by any of several facilities, so a facility that is out of stock
is covered by one that is in stock. Here too, the fulfillment literature focuses on the real-time allocation problem of choosing which facility serves an arriving order given the inventory on hand \cite{acimovic2015making}. Even for a single SKU, this coupling makes replenishment hard to optimize: \citet{acimovic2017mitigating} show that allocating a system-wide order across facilities with local base-stock rules induces oscillations as demand ``spills over'' to farther facilities; they argue that the
resulting dynamics are unlikely to be characterized exactly in a real network. This aspect of fulfillment networks is closely related to two older ideas. First, flexibility is an imperfect form of ``risk pooling'': the facilities within reach of a customer act as a single pooled stock, which lowers the inventory needed for a given level of service \cite{eppen1979centralization}. Second, flexible fulfillment is closely related to lateral transshipment, in which one location's stockout is replenished from another location's stock \cite{lee1987multiechelon,axsater1990modelling,axsater2003decision,paterson2011inventory}. Serving a customer directly from a more distant facility, without replenishing the closer facility, is what \citet{yang2007capacitated} call a ``virtual'' transshipment. The idea dates back at least to the management of spare parts in military logistics, where parts are stocked at bases and a central depot \cite{sherbrooke1968metric} and bases far from the depot resupply one another \cite{lee1987multiechelon}. Beyond inventory, the same structure recurs across operations. In emergency vehicle dispatch, the hypercube queueing model of \citet{larson1974hypercube} treats sending the nearest available unit as flexible service, an imperfect form of pooling, together with the spillover it creates across districts; the exact model requires the joint state of every unit. Follow-on work overcame that curse of dimensionality with an independence
approximation across units \cite{larson1975approximating}. This review highlights that the coupling across locations created by flexible service recurs across operations. For our goal of evaluating whether a fulfillment network is well positioned to meet arriving demand, random graph models prove effective at overcoming the high dimensionality of the state. Whether a similar approach is useful for other multi-location problems remains an open question. 

\paragraph{Configuration models and network science.} Our model has its roots in the network science literature. Random graphs with a
prescribed (nonrandom) degree sequence go back to \citet{bender1978asymptotic} and
\citet{molloy1995critical}. They can be extended to bipartite graphs with a degree
distribution on each side \citep{newman2001random}. A variant of this model fixes
the expected value of the degrees rather than their realization. This gives the
exponential random graph of \citet{holland1981exponential}, which is also the
maximum-entropy distribution consistent with the constraints \citep{park2004statistical}: among all distributions over graphs that reproduce the degrees, it is the one that assumes ``least'', and it has independent edges with logistic probabilities. The bipartite version is the bipartite configuration model of \citet{saracco2015randomizing}, applied there to countries and the products they export. \citet{cimini2019statistical} review this model family and the two applications of
it: as a null model, to detect patterns in a network beyond what its degrees identify, and as a reconstruction tool, to recover a network from aggregate information when the full structure is not observed. The field has also asked what happens when the model is matched only to an observed degree distribution rather than to each node's degree \citep{vanderhoorn2017sparse}, which
is the approach we took with the SKU and facility breadth distributions.

Four things distinguish our use of these random graph models. First, the real network is engineered rather than emerging organically, which the review of \citet{cimini2019statistical} names as the setting where local-constraint models are expected to fall short.  Second, the constraints are weighted by demand, which changes the entropy being maximized (Appendix~\ref{app:maxent}).  Third, we evaluate the model on operational outcomes, such as whether an order can ship from one nearby facility, where the network-science literature typically uses topological statistics such as clustering or assortativity.
Finally, whereas that literature treats the degree distributions as given, we optimize over them in Section~\ref{sec:shape} to characterize ideal inventory states. 

\section{Limitations and open directions}
\label{sec:limits}

This paper compressed the inventory state of a fulfillment network to two
distributions, of breadth across SKUs and of breadth across facilities, and showed
on an industrial-scale network that the maximum-entropy model given these
distributions reproduces how well the network is positioned to fulfill orders. In a stylized version of the model, we then characterized which shapes of the two distributions are best. We close with two limitations and one open direction.

\paragraph{Structure beyond the two breadth distributions.} We evaluate the model on a particular
network with some homogeneity in it: a set of facilities in the United States that
intend to carry a similar selection of products. The model can break down in other
settings. The simplest is when a region is defined too broadly. Facilities serving
Germany and facilities serving France cannot be expected to carry the same SKUs, if
only because of language, and that is a different matter from the random stockouts
of Section~\ref{sec:vignette}. A network with strongly differentiated facility
types could produce the same effect if only some facilities can carry large
categories of SKUs. More subtly, the model mispredicts consolidation if specific
SKUs are predictably co-ordered and inventory is managed so that they are
predictably in or out of stock together at the same facility.

\paragraph{Enriching the features.} Many of these issues can be addressed by
enriching the features of Section~\ref{sec:model}: instead of conditioning only on
SKU and facility breadth, condition also on whatever features prediction needs,
such as facility type. The compression weakens, however, as the number of required
features grows.

\paragraph{How to maintain good inventory states.} We study what good inventory
states look like, as snapshots taken across time, but we do not study how to steer
decisions toward reaching and maintaining such states. Reinforcement learning with
reward functions shaped by this model, for instance rewards for breadth, is one way
to take that up. We leave that as a direction for future
work.

\appendix

\section{Existence and uniqueness of the calibrated model}
\label{app:calibration}

For scores $\alpha\in\mathbb{R}^m$ and $\gamma\in\mathbb{R}^n$, let
$\hat P(\cdot\mid\alpha,\gamma)$ be the distribution on stocking matrices under
which cells are independent with $\mathrm{logit}\Pr(X_{ij}=1)=\alpha_i+\gamma_j$:
\begin{equation}
\label{eq:expfam}
\hat P(X\mid\alpha,\gamma)=\prod_{i=1}^m\prod_{j=1}^n
\frac{\exp\big((\alpha_i+\gamma_j)X_{ij}\big)}{1+\exp(\alpha_i+\gamma_j)} .
\end{equation}
Section~\ref{sec:model} selects the member of this family that reproduces the
observed breadths. Written cell by cell, the calibration conditions
\eqref{eq:calib} read
\begin{equation}
\label{eq:calib-app}
\frac1n\sum_j\sigma(\alpha_i+\gamma_j)=s_i\quad\text{for all }i,
\qquad
\sum_i\lambda_i\,\sigma(\alpha_i+\gamma_j)=\ell_j\quad\text{for all }j .
\end{equation}
The next result shows that such scores exist, that they determine $\hat P$
uniquely, and that they maximize a demand-weighted likelihood. Define
\begin{equation}
\label{eq:loglik}
\mathcal{J}(\alpha,\gamma):=
\sum_i\lambda_i\sum_j\Big[X_{ij}(\alpha_i+\gamma_j)-\log\big(1+e^{\alpha_i+\gamma_j}\big)\Big],
\end{equation}
the log-likelihood of the observed matrix under \eqref{eq:expfam} with the row of
SKU $i$ weighted by its demand share.

\begin{proposition}
\label{prop:calibration}
Suppose the observed breadths lie in the interior of the set of breadths
realizable by matrices in $[0,1]^{m\times n}$. Then:
\begin{enumerate}
\item[(i)] A solution of \eqref{eq:calib-app} exists, and every solution defines
the same distribution $\hat P$.
\item[(ii)] At any solution, $\alpha_i$ depends on $i$ only through $s_i$, and
$\gamma_j$ on $j$ only through $\ell_j$.
\item[(iii)] The solutions of \eqref{eq:calib-app} are exactly the maximizers of
the concave function $\mathcal{J}$.
\end{enumerate}
\end{proposition}

The hypothesis holds for our data and fails only in degenerate cases, such as a
SKU stocked at every facility or at none, for which no finite score exists.

\begin{proof}
We prove (iii) first. Expanding \eqref{eq:loglik},
\[
\mathcal{J}(\alpha,\gamma)=n\sum_i\lambda_i s_i\alpha_i+\sum_j \ell_j\gamma_j
-\sum_i\lambda_i\sum_j\log\big(1+e^{\alpha_i+\gamma_j}\big),
\]
so its partial derivatives are the breadth residuals
\[
\frac{\partial\mathcal{J}}{\partial\alpha_i}
=n\lambda_i\Big(s_i-\frac1n\sum_j\sigma(\alpha_i+\gamma_j)\Big),
\qquad
\frac{\partial\mathcal{J}}{\partial\gamma_j}
=\ell_j-\sum_i\lambda_i\,\sigma(\alpha_i+\gamma_j),
\]
and the stationary points of $\mathcal{J}$ are exactly the solutions of
\eqref{eq:calib-app}. The Hessian is
$-\sum_{i,j}\lambda_i\,\sigma'(\alpha_i+\gamma_j)\,(e_i+f_j)(e_i+f_j)^{\!\top}$,
with $e_i$ and $f_j$ the coordinate vectors for $\alpha_i$ and $\gamma_j$. Each
term is negative semidefinite, so $\mathcal{J}$ is concave and every stationary point
is a maximizer. This proves (iii).

For (i), a vector $(u,v)$ lies in the null space of the Hessian only if
$u_i+v_j=0$ for every pair $(i,j)$, that is, only along the shift direction
$(\mathbf 1,-\mathbf 1)$. The maximizers of a concave function whose Hessian has
this null space everywhere form a single line in that direction, so any two
solutions of \eqref{eq:calib-app} are of the form $(\alpha,\gamma)$ and
$(\alpha+t,\gamma-t)$ for some $t\in\mathbb{R}$. The sums $\alpha_i+\gamma_j$,
and hence $\hat P$, are the same at both. Existence is the standard condition for
exponential families: the likelihood attains its maximum when the observed
sufficient statistic lies in the interior of the set of realizable means
\citep[Theorem~3.3]{wainwright2008graphical}; the demand weights rescale the rows
without changing the argument.

For (ii), fix a solution $(\alpha,\gamma)$. The left side of the SKU condition in
\eqref{eq:calib-app}, $\frac1n\sum_j\sigma(\alpha_i+\gamma_j)$, is strictly
increasing in $\alpha_i$ and involves no other SKU. Given $\gamma$ it therefore has
exactly one root, which depends on $i$ only through $s_i$, so two SKUs with the same
breadth have the same score. The same argument applied to the facility condition
shows that two facilities with the same breadth have the same score.
\end{proof}

\paragraph{Computing the maximum-likelihood estimate.} The problem of maximizing \eqref{eq:loglik} defines a standard logistic regression with one fixed effect per SKU and one per facility and no other covariates. Its objective is concave, and we can solve it by coordinate ascent,
alternately updating each $\alpha_i$ and each $\gamma_j$ to the root of its margin
condition and centering $\gamma$ after each sweep. This procedure is sometimes called iterative proportional fitting, and it converges to the unique maximizer
\citep[\S6.1.2]{wainwright2008graphical}.

\paragraph{Avoiding scaling with the number of SKUs.} Because a SKU enters the model only through its breadth, a one-dimensional quantity, the problem can be solved approximately with no dependence on the number of SKUs. Two SKUs of equal breadth receive equal scores, so we replace the SKUs by $G=400$ demand-weighted quantiles of the breadth distribution, solve for one score per quantile and one per facility, and interpolate $\alpha(s)$ between quantiles. The inputs are the breadth distribution and the facility breadths; the stocking matrix is never formed explicitly.

 \section{The maximum-entropy characterization}
\label{app:maxent}

Section~\ref{sec:model} states that $\hat{P}$ is the maximum-entropy distribution among all
distributions reproducing the SKU and facility breadths. We now make that precise.
Everything in the model weights SKUs by demand: SKU breadth is averaged under
$\boldsymbol\lambda$, and facility breadth is demand-weighted. The maximum-entropy
interpretation of $\hat{P}$ relies on adopting a similar weighting of entropy. To
capture this, we imagine observing the rows of $X$ corresponding to the SKUs in a
representative customer order, viewed as a random subset $O$ drawn independently of
$X$. Write this submatrix as $X_{O,\cdot}$. Precisely, we assume the inclusion
probability of a SKU matches its demand share:
\begin{equation}
\label{eq:inclusion}
\Pr(i\in O)=\kappa\,\lambda_i,\qquad \kappa=\mathbb{E}[|O|].
\end{equation}
With this in place, we define the conditional entropy of $X\sim P$ viewed at the
random rows $O$ as
\begin{equation}
\label{eq:demand-entropy}
\mathcal{E}(P\mid O):=\mathbb{E}\big[-\log P(X_{O,\cdot})\big],
\end{equation}
where the expectation is over independent draws of $X\sim P$ and $O$ drawn from its distribution. 

Let $\mathcal{P}$ denote all distributions over binary stocking matrices that
satisfy the two breadth constraints \eqref{eq:calib}. To avoid degeneracies, assume that the breadths $S$ and $L$ lie strictly between 0 and 1. Notice that beyond the mild restrictions these constraints impose, the distribution could have almost arbitrary dependence structure. The next result shows that the independent process $\hat{P}$ maximizes entropy among all feasible distributions.

\begin{proposition}[Maximum-entropy placement]
\label{prop:maxent}
$\hat{P}\in\operatorname*{arg\,max}_{P\in\mathcal{P}}\mathcal{E}(P\mid O)$. Moreover,
if $P$ is another maximizer, then $X\sim P$ and $\hat{X}\sim\hat{P}$ satisfy
$X_{o,\cdot}\overset{d}{=}\hat{X}_{o,\cdot}$ for every $o$ in the support of $O$.
\end{proposition}

Informally, the result says that among all distributions obeying the two breadth
constraints, $\hat P$ maximizes uncertainty -- stays as agnostic as possible -- about
the in-stock patterns of a collection of \emph{demanded} SKUs. The second part of the
statement concerns uniqueness: $\hat P$ is essentially the \emph{only} maximizer,
provided the observation process $O$ can surface enough SKUs at once. Any competing
maximizer must agree with $\hat P$ on the joint in-stock pattern of every set of rows
$O$ can present, so if $O$ places positive probability on sets rich enough to pin
down the dependence structure, the two distributions coincide.

\begin{proof}[Proof of Proposition~\ref{prop:maxent}]
Write $p_{ij}=\mathbb E_P[X_{ij}]$ for the mean matrix of a distribution $P$ and
$h(u)=-u\log u-(1-u)\log(1-u)$ for the binary entropy. Since $O\perp X$, the
objective \eqref{eq:demand-entropy} is $\mathcal{E}(P\mid O)=\mathbb E_O[H_P(X_{O,\cdot})]$,
the expected Shannon entropy of the observed submatrix.

\paragraph{Step 1: maximizing entropy among independent distributions.} For a
distribution with independent cells $X_{ij}\sim\mathrm{Bern}(p_{ij})$, each row has
entropy $B_i(p):=\sum_j h(p_{ij})$, and by \eqref{eq:inclusion}
\[
\mathcal{E}(P\mid O)\;=\;\sum_{i=1}^m \Pr(i\in O)\,B_i(p)\;=\;\kappa\,F(p),
\qquad F(p):=\sum_{i=1}^m\lambda_i\,B_i(p).
\]
Among such distributions, maximizing the demand-weighted entropy subject to the two
breadth constraints is therefore the convex program
\begin{equation}
\label{eq:primal}
\max_{p\in[0,1]^{m\times n}} F(p)
\quad\text{subject to}\quad
\frac1n\sum_{j=1}^n p_{ij}=s_i\ \ (i\le m),\qquad
\sum_{i=1}^m\lambda_i\,p_{ij}=\ell_j\ \ (j\le n).
\end{equation}
The feasible set is nonempty, since the mean of the observed matrix satisfies both
constraint families, and it is compact and convex; $F$ is continuous and strictly
concave. Hence \eqref{eq:primal} has a unique maximizer $\hat p$. Because every
breadth lies strictly inside $(0,1)$ and $h'(u)\to\pm\infty$ at the endpoints,
$\hat p$ is  an interior point of $[0,1]^{m\times n}$, so it satisfies the stationarity conditions of the Lagrangian
\[
\Psi(p,a,c)\;=\;F(p)+\sum_{i=1}^m a_i\Big(s_i-\frac1n\sum_{j}p_{ij}\Big)
+\sum_{j=1}^n c_j\Big(\ell_j-\sum_{i}\lambda_i p_{ij}\Big),
\]
namely $\lambda_i\,h'(\hat p_{ij})=a_i/n+\lambda_i c_j$ for every cell. Since
$h'(u)=-\mathrm{logit}(u)$,
\begin{equation}
\label{eq:stationarity}
\mathrm{logit}\,\hat p_{ij}\;=\;-\frac{a_i}{n\lambda_i}-c_j\;=:\;\alpha_i+\gamma_j .
\end{equation}
The form is additive because the demand weight on the objective cancels the demand
weight on the facility constraint; the unweighted entropy $\sum_{ij}h(p_{ij})$ would
leave the multiplier attached to $\lambda_i$ and give $\sigma(\alpha_i+\lambda_i\gamma_j)$
instead. %

By \eqref{eq:stationarity} and the constraints of \eqref{eq:primal}, the scores
$(\alpha,\gamma)$ solve the calibration conditions \eqref{eq:calib-app}. By
Proposition~\ref{prop:calibration}(i), $\hat p$ is therefore the mean matrix of
$\hat P$, and in particular $\hat P\in\mathcal P$.

\paragraph{Step 2: dependence cannot increase entropy.}
Fix any $P\in\mathcal P$, which need not have independent entries, and any
$o\subseteq\{1,\dots,m\}$. Subadditivity of Shannon entropy over the $\lvert o\rvert n$
entries of $X_{o,\cdot}$ gives
\begin{equation}
\label{eq:subadd}
H_P(X_{o,\cdot})\;\le\;\sum_{i\in o}\sum_{j=1}^n H_P(X_{ij})\;=\;\sum_{i\in o}B_i(p),
\end{equation}
where the last step uses that the marginal distribution of $X_{ij}$ is $\mathrm{Bern}(p_{ij})$. As $O\perp X$, taking $\mathbb E_O$ and using the inclusion probability \eqref{eq:inclusion},
\begin{equation}
\label{eq:chain}
\mathcal{E}(P\mid O)\;\le\;\sum_{i=1}^m\Pr(i\in O)\,B_i(p)
\;=\;\kappa\sum_{i=1}^m\lambda_i B_i(p)\;=\;\kappa\,F(p)\;\le\;\kappa\,F(\hat p).
\end{equation}
The final inequality uses that $\hat{p}$ maximizes $F$ over feasible $p$. Under $\hat P$ all $mn$ entries
are independent, so \eqref{eq:subadd} holds with equality for every $o$, and $p=\hat
p$ makes the last step an equality; hence $\mathcal{E}(\hat P\mid O)=\kappa\,F(\hat
p)$, which by \eqref{eq:chain} dominates $\mathcal{E}(P\mid O)$ for all $P\in\mathcal
P$. So $\hat P$ is a maximizer.

\paragraph{Step 3: uniqueness of the entropy maximizer.}
We first recall a general identity: for any random vector $Y=(Y_1,\dots,Y_N)$,
\[
\sum_\ell H(Y_\ell)-H(Y)=D\Big(P_Y\,\Big\|\,\prod_\ell P_{Y_\ell}\Big)\;\ge\;0 .
\]
It follows that entropy is subadditive, and the gap between the joint entropy $H(Y)$
and the total entropy of its coordinates $\sum_\ell H(Y_\ell)$ vanishes if and only
if the coordinates are independent.

Let $P\in\mathcal P$ be a maximizer. Since $O$ is independent of $X$,
\[
\mathcal{E}(P\mid O)
=\mathbb E_{o\sim\mathrm{Law}(O)}\big[H_P(X_{o,\cdot})\big]
\;\le\;\mathbb E_{o\sim\mathrm{Law}(O)}\Big[\sum_{i\in o}\sum_{j=1}^n H_P(X_{ij})\Big]
=\kappa F(p)\;\le\;\kappa F(\hat p)=\mathcal{E}(\hat P\mid O),
\]
where the first inequality is subadditivity of entropy applied for each $o$, and
the second is the maximality of $\hat p$. Because $P$ is a maximizer, both
inequalities are equalities. Equality in the second gives $p=\hat p$, since $F$ has
a unique maximizer over the feasible set of \eqref{eq:primal}. This establishes that
$P$ must have $\hat{p}$ as its marginal distribution.

Now we prove that $P$ must draw cells $X_{i,j}$ independently. Equality in the
first is equality of expectations of two quantities ordered pointwise in $o$, so
subadditivity holds with equality for every $o$ in the support of $O$. That is,
$H_P(X_{o,\cdot})=\sum_{i\in o}\sum_{j=1}^n H_P(X_{ij})$ for every $o$ in the
support of $O$. Therefore, for every such $o$ the entries of $X_{o,\cdot}$ are
independent under $P$.
\end{proof}

\section{Proofs and derivations for Section~\ref{sec:shape}}
\label{app:shape-proofs}

\paragraph{Breadth costs that vary with demand.}
With cost $c\sum_i s_i\lambda_i^{\theta}$, the objective separates across SKUs
into terms $C\lambda_i/s_i + c\,s_i\lambda_i^{\theta}$, each strictly convex on
$(0,1]$. The stationary point solves $C\lambda_i/s_i^2 = c\lambda_i^{\theta}$,
giving $s_i^*=\min\{1,\sqrt{C\lambda_i^{1-\theta}/c}\}$. At $\theta=0$ this is the
square-root law; at $\theta=1$ every SKU has the same breadth.

\paragraph{Proof of Proposition~\ref{prop:compression}.}
By \eqref{eq:delay-weight} the objective is $\sum_i \big(C w_i/s_i + c\,s_i\big)$.
Each term is strictly convex on $(0,1]$ and diverges as $s_i\to0$, so its minimizer
is the stationary point projected onto $(0,1]$, which is the stated expression. The
hypothesis makes $s_i^*$ nondecreasing in $\lambda_i$, so breadth and demand rank
SKUs the same way and the $w_i$ used above are the correct ones. The objective is
convex in the whole profile, since $\min_{i\in O}s_i$ is concave and $1/x$ is
convex and decreasing, so these conditions are sufficient for a global minimum.

If $w_i$ is not nondecreasing in $\lambda_i$, the formula would ask a faster SKU to
take less breadth than a slower one, contradicting the ranking the derivation used.
This can occur at the head of the catalog: the fastest SKUs are rarely the
narrowest in any order, so the demand they delay can fall as their demand rises.
The optimum then holds an interval $G$ of adjacent SKUs at a common breadth
$s_G=\min\{1,\sqrt{C w_G/(c\,|G|)}\}$, where $w_G=\sum_{i\in G}w_i$, with the
intervals found by pooling adjacent violators. Convexity makes the pooled profile
the exact global optimum.

\section{Analysis of the nested design}
\label{app:extremal}

This appendix proves the extremal claim of Lemma~\ref{lem:nested-margin}, together with
a uniqueness property of the nested design (Lemma~\ref{lem:rigidity} below). Throughout, the
breadth margin $\mathcal{S}$ is fixed and $(p,\mathcal{L})$ is an admissible pair in the
sense of Definition~\ref{def:admissible}. Recall
$\bar F_{\mathcal{S}}(s)=\Pr_{S\sim\mathcal{S}}(S\ge s)$, and that the nested cell function is
given by \eqref{eq:nested-p} with rate margin $\mathcal{L}^*$ the distribution of
$\bar F_{\mathcal{S}}(U)$, $U\sim\mathrm{Uniform}[0,1]$.

\subsection{Admissibility of the nested design (Claimed in Lemma~\ref{lem:nested-margin})}
Let $S_{\min}$ be the cutoff of a randomly sampled facility, so that its breadth is
$L=\bar F_{\mathcal{S}}(S_{\min})$. A SKU of breadth $s$ is present in a share $s$
of facilities, and it is present in a given facility if and only if
$S_{\min}\le s$. Hence $\Pr(S_{\min}\le s)=s$, so $S_{\min}$ is uniform on $[0,1]$
and $L$ has the distribution of $\bar F_{\mathcal{S}}(U)$. The SKU condition holds by
construction. For the facility condition, a facility of breadth
$\ell=\bar F_{\mathcal{S}}(s)$ stocks exactly the SKUs of breadth at least $s$,
whose demand share is $\bar F_{\mathcal{S}}(s)=\ell$. 

\subsection{Background on second-order stochastic dominance}

The majorization claim in Lemma~\ref{lem:nested-margin} compares two facility
breadth distributions with the same mean. The classical theory of second-order
stochastic dominance \citep{hadar1969rules,hanoch1969efficiency} relates three
statements about such a pair, all of which say that one is more dispersed than the
other:
\begin{enumerate}
\item[(i)] one random variable is a \emph{mean-preserving spread} of the other;
\item[(ii)] the expected value of \emph{every} convex function is at least as large
under the more dispersed distribution;
\item[(iii)] a one-parameter family of test functions, defined below, is ordered
pointwise.
\end{enumerate}
We state the definitions, then the equivalence. Statement (ii) is the conclusion of
the lemma, and statement (iii) is what we verify in the proof.

A random variable $Y$ is a mean-preserving spread of $X$ if there are
$X'\overset{d}{=}X$ and $W$ with $Y\overset{d}{=}X'+W$ and $\mathbb{E}[W\mid X']=0$.
That is, $Y$ is $X$ plus conditionally mean-zero noise.

For a distribution $\nu$ on $[0,1]$ and $u\in[0,1]$, define the test function
\begin{equation}
\label{eq:coverage-curve}
T_\nu(u)\;:=\;\max_{A:\;\nu(A)=u}\ \mathbb{E}_{x\sim\nu}\big[x\,\mathbf 1\{x\in A\}\big] ,
\end{equation}
the total mass contributed by the largest $u$-share of the distribution. Equivalently,
$T_\nu(u)=\int_0^u q_\nu(v)\,dv$, where $q_\nu(v)=\inf\{x:\nu((x,1])\le v\}$ is the
$v$-th largest value under $\nu$. Thus $T_\nu$ is increasing and concave, with
$T_\nu(0)=0$ and $T_\nu(1)=\mathbb{E}_\nu[x]$. For a facility breadth distribution
$\mathcal{L}$, $T_{\mathcal{L}}(u)$ is the demand covered by the best $u$-share of
facilities, and a more dispersed $\mathcal{L}$ concentrates more demand in its best
facilities.

\begin{theorem}[Classical]
\label{thm:mps}
Let $\mu,\nu$ be distributions on $[0,1]$ with the same mean, and let $X\sim\mu$,
$Y\sim\nu$. The following are equivalent:
\begin{enumerate}
\item[(i)] $Y$ is a mean-preserving spread of $X$;
\item[(ii)] $\mathbb{E}[\varphi(X)]\le\mathbb{E}[\varphi(Y)]$ for every convex
$\varphi$;
\item[(iii)] $T_\mu(u)\le T_\nu(u)$ for every $u\in[0,1]$.
\end{enumerate}
If these hold and $\mathbb{E}[\varphi(X)]=\mathbb{E}[\varphi(Y)]$ for some strictly
convex $\varphi$, then $\mu=\nu$.
\end{theorem}

 \subsection{Proof of the majorization claim in Lemma~\ref{lem:nested-margin}}

Lemma~\ref{lem:nested-margin} asserts that $\mathcal{L}^*$ is a mean-preserving spread
of every admissible $\mathcal{L}$. The two distributions have the same mean, as
recorded after Definition~\ref{def:admissible}, so by Theorem~\ref{thm:mps} the claim
is equivalent to the ordering of test functions
\[
T_{\mathcal{L}}(u)\;\le\;T_{\mathcal{L}^*}(u)\qquad\text{for every } u\in[0,1].
\]
The test function has a concrete meaning here. For a set $A$ containing a share $u$
of facilities, $\mathbb{E}_{\mathcal L}[L\,\mathbf 1\{L\in A\}]$ is the average over
facilities in $A$ of the demand share they stock, scaled by $u$; equivalently, for a
SKU $I$ drawn by demand and a facility $J$ drawn uniformly, it is
$\Pr(J\in A,\ X_{IJ}=1)$, the demand-weighted mass of stocking pairs that fall in
$A$. Since the test function maximizes over $A$, $T_{\mathcal{L}}(u)$ is this mass for the \emph{broadest} $u$-share of facilities,
and the claim is that the nested design puts more of the network's stocking in its
broadest facilities than any admissible alternative. The next lemma proves this.

\begin{lemma}[Breadth budget]
\label{lem:budget}
For every admissible pair $(p,\mathcal{L})$ and every $u\in[0,1]$,
\[
T_{\mathcal{L}}(u)\;\le\;\mathbb{E}_{\mathcal{S}}\big[\min(S,u)\big]\;=\;T_{\mathcal{L}^*}(u).
\]
\end{lemma}

\begin{proof}
Fix $u$ and a set $A$ of facilities with $\mathcal{L}(A)=u$. For each breadth $s$, the
demand a breadth-$s$ SKU contributes inside $A$ obeys two ceilings,
\[
\mathbb{E}_{\mathcal{L}}\big[p(s,L)\mathbf 1\{L\in A\}\big]
\;\le\;\mathbb{E}_{\mathcal{L}}\big[p(s,L)\big]\;=\;s
\qquad\text{and}\qquad
\mathbb{E}_{\mathcal{L}}\big[p(s,L)\mathbf 1\{L\in A\}\big]
\;\le\;\mathcal{L}(A)\;=\;u ,
\]
the first because $p\ge0$, so the SKU's entire breadth budget is $s$; the second because
$p\le1$, so the capacity of a $u$-share of facilities is $u$. Hence the contribution is
at most $\min(s,u)$. Using the rate condition of \eqref{eq:admissible} and then Fubini,
\[
\mathbb{E}_{\mathcal{L}}\big[L\,\mathbf 1\{L\in A\}\big]
=\mathbb{E}_{\mathcal{L}}\Big[\mathbb{E}_{\mathcal{S}}\big[p(S,L)\big]\mathbf 1\{L\in A\}\Big]
=\mathbb{E}_{\mathcal{S}}\Big[\mathbb{E}_{\mathcal{L}}\big[p(S,L)\mathbf 1\{L\in A\}\big]\Big]
\;\le\;\mathbb{E}_{\mathcal{S}}\big[\min(S,u)\big] .
\]
Maximizing the left side over such $A$ gives the inequality. For the identity, write
$\min(s,u)=\int_0^u\mathbf 1\{v\le s\}\,dv$ and take expectations inside the integral:
$\mathbb{E}_{\mathcal{S}}[\min(S,u)]=\int_0^u \bar F_{\mathcal{S}}(v)\,dv$. Since
$\bar F_{\mathcal{S}}$ is nonincreasing and $\mathcal{L}^*$ is the distribution of
$\bar F_{\mathcal{S}}(U)$, the $v$-th largest rate under $\mathcal{L}^*$ is
$\bar F_{\mathcal{S}}(v)$, so that integral is exactly $T_{\mathcal{L}^*}(u)$.
\end{proof}

\subsection{Uniqueness of the nested design}

We now show that only the nested design produces $\mathcal{L}^*$. Any other design
stocks some SKU at a narrower facility than the nested design would, which moves
stocking away from the broadest facilities and changes the facility breadth
distribution.

\begin{lemma}[Uniqueness]
\label{lem:rigidity}
If $(p,\mathcal{L}^*)$ is admissible, then $p=p^*$ almost everywhere.
\end{lemma}

\begin{proof}
Recall the survival function 
$\bar F_{\mathcal{S}}(s)=\Pr_{S\sim\mathcal{S}}(S\ge s)$ evaluates the demand share of SKUs with breadth at least $s$.  Define $w(s,\ell):=\bar F_{\mathcal{S}}(s)-\ell$. By \eqref{eq:nested-p},
$p^*(s,\ell)=\mathbf 1\{w(s,\ell)\le0\}$. 

\emph{Step 1: the integral of $w\,p$ does not depend on $p$.} Let $(p,\mathcal{L}^*)$
be admissible. Integrating the first term of $w$ and applying the SKU condition in
\eqref{eq:admissible}, then integrating the second term and applying the facility
condition,
\[
\iint w(s,\ell)\,p(s,\ell)\,d\mathcal{L}^*(\ell)\,d\mathcal{S}(s)
=\mathbb{E}_{\mathcal{S}}\big[\bar F_{\mathcal{S}}(S)\,S\big]-\mathbb{E}\big[(L^*)^2\big].
\]
The right side depends only on $\mathcal{S}$ and $\mathcal{L}^*$, so the integral
takes the same value for $p$ and for $p^*$.

\emph{Step 2: $w\,p\ge w\,p^*$ pointwise.} Where $w\le0$, we have $p^*=1$ and
$p\le1$, so $w\,p\ge w\,p^*$. Where $w>0$, we have $p^*=0$ and $p\ge0$, so
$w\,p\ge0=w\,p^*$.

\emph{Step 3: $p\le p^*$ almost everywhere.} By Steps 1 and 2, the function
$w\,(p-p^*)$ is nonnegative and integrates to zero, so it vanishes almost
everywhere. Hence $p=p^*$ almost everywhere on the set where $w\neq0$. On the set
where $w=0$, $p^*=1\ge p$. Together, $p\le p^*$ almost everywhere.

\emph{Step 4: $p=p^*$ almost everywhere.} Both $p$ and $p^*$ satisfy the SKU
condition in \eqref{eq:admissible}, so for $\mathcal{S}$-almost every $s$,
$\mathbb{E}_{\mathcal{L}^*}\big[p^*(s,L)-p(s,L)\big]=s-s=0$. The integrand is
nonnegative by Step 3, so it is zero for $\mathcal{L}^*$-almost every $\ell$.
\end{proof}

\bibliographystyle{plainnat}
\bibliography{refs}

\pagebreak 
\end{document}